\documentclass[10pt,twocolumn,letterpaper]{article}

\usepackage[pagenumbers]{cvpr} 

\makeatletter
\def\paragraph{\@startsection{paragraph}{4}{\z@}
   {3ex \@plus 1ex \@minus .2ex}{-0.6em}{\normalfont\normalsize\bfseries}}

\makeatletter
\renewenvironment{abstract}{%
  \centerline{\large\bf Abstract}%
  \vspace*{6pt}%
  \it
}{%
  \par
}

\usepackage[dvipsnames]{xcolor}
\usepackage{colortbl}
\usepackage{booktabs}
\usepackage{floatrow}
\definecolor{lightred}{RGB}{255, 220, 220}
\definecolor{lightyellow}{rgb}{1.0, 1.0, 0.8}
\definecolor{lightgreen}{RGB}{215,233,218}
\usepackage{amsmath}

\usepackage{multirow,graphicx} 
\providecolor{better1}{HTML}{DDEBF2} \providecolor{better2}{HTML}{B6D7E8} \providecolor{better3}{HTML}{8DC2DC} \providecolor{better4}{HTML}{6EAED2}
\providecolor{worse1}{HTML}{FBE4D6} \providecolor{worse2}{HTML}{F9C6AC} \providecolor{worse3}{HTML}{F5AA89} \providecolor{worse4}{HTML}{EA8E70}

\usepackage{balance}
\usepackage{pifont}

\usepackage{xcolor}
\usepackage{booktabs,tikz}

\usepackage{xcolor}
\definecolor{aogreen}{rgb}{0.0, 0.5, 0.0}

\newcommand{\R}{\mathbb{R}}
\newcommand{\X}{\mathbf{X}}
\newcommand{\Z}{\mathbf{Z}}
\newcommand{\z}{\mathbf{z}}

\definecolor{cvprblue}{rgb}{0.21,0.49,0.74}
\usepackage[pagebackref,breaklinks,colorlinks,allcolors=cvprblue]{hyperref}

\def\confName{CVPR}
\def\confYear{2027}

\usepackage{longtable}
\usepackage{booktabs}

\definecolor{forestgreen}{RGB}{34,139,34}
\definecolor{navyblue}{RGB}{65,105,225}
 
\definecolor{tzhigh}{HTML}{1F78D1}\definecolor{tzlow}{HTML}{E0393E}
\def\tzdots#1{\tikz[baseline=-0.65ex]{\foreach \i in {1,...,4}{\ifnum\i>#1\relax\def\tzc{tzlow}\else\def\tzc{tzhigh}\fi\fill[\tzc] (\i*1.65ex,0) circle (0.68ex);}}}

\title{Does \emph{Where} Matter? Understanding Positional Debias in \\Vision Foundation Models}
\providecommand{\Name}[1]{#1}
\providecommand{\nametag}[1]{#1}
\providecommand{\addr}{}

\author{%
\Name{{À}lex {Pujol Vidal}\nametag{$^{1,2,3}$\thanks{Equal contribution. Correspondence: alexpv@create.aau.dk, jmal@create.aau.dk}}}\quad
\Name{João Alves\nametag{$^{1,3*}$}}\quad
\Name{Filip Slezák\nametag{$^{1,3,4}$}}\quad
\Name{Joakim Bruslund Haurum\nametag{$^{3,5}$}}\\
\Name{Rikke Gade\nametag{$^{1,3}$}}\quad
\Name{Andreas Møgelmose\nametag{$^{1,3}$}}\quad
\Name{Kamal Nasrollahi\nametag{$^{1,2,3}$}}\quad
\Name{Sergio Escalera\nametag{$^{1,3,6}$}}\\
\Name{Morten Stigaard Laursen\nametag{$^{4}$}}\quad
\Name{Thomas B. Moeslund\nametag{$^{1,3}$}}\quad
\Name{Neelu Madan\nametag{$^{1,3}$}}\\
\addr \small $^{1}$Aalborg University, Denmark\quad
\small $^{2}$Milestone Systems A/S, Denmark\quad
\small $^{3}$Pioneer Centre for AI, Denmark\quad
\small $^{4}$AGCO A/S, Denmark\\
\small $^{5}$University of Southern Denmark, Denmark\quad
\small $^{6}$University of Barcelona and Computer Vision Center, Spain
}

\begin{document}

\twocolumn[{%
\renewcommand\twocolumn[1][]{#1}%
\maketitle

\vspace{-3em}
\begin{center}
  \captionsetup{type=figure}
  \includegraphics[width=\textwidth]{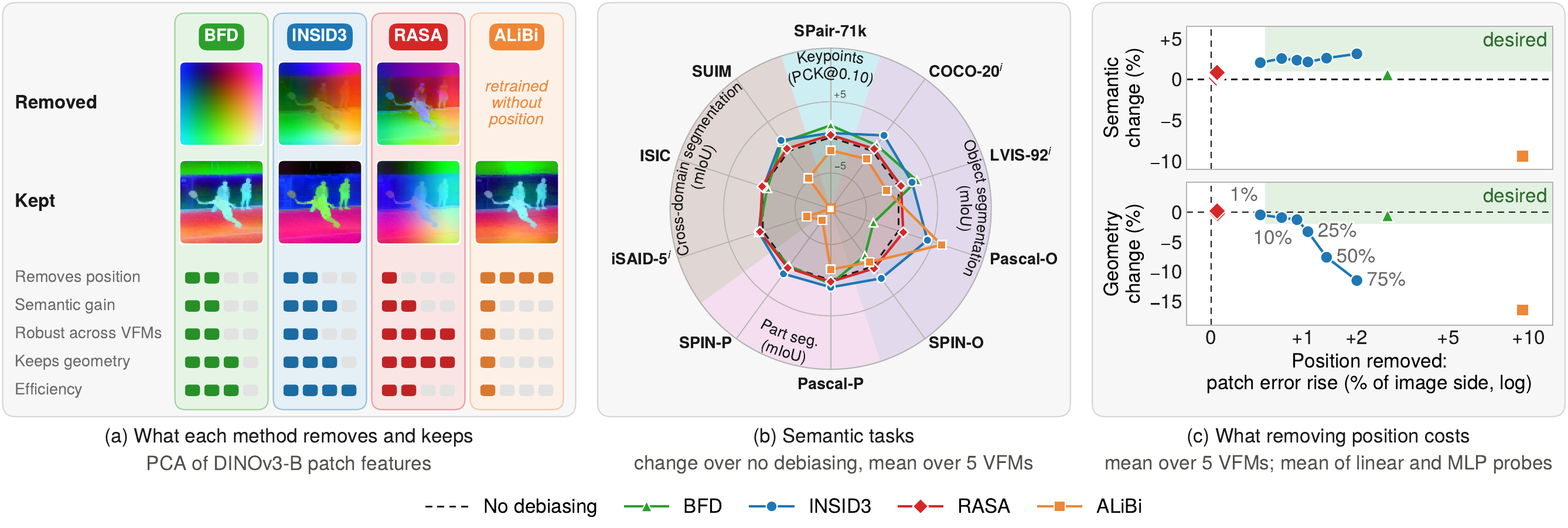}\par\vspace{1pt}\nointerlineskip
  \noindent\parbox[t]{0.07\textwidth}{\vspace{0pt}%
    \includegraphics[width=\linewidth]{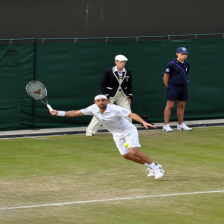}\par
    \vspace{1pt}{\centering\sffamily\footnotesize Input\par}}%
  \hspace*{0.008\textwidth}%
  \parbox[t]{0.07\textwidth}{\vspace{0pt}%
    \includegraphics[width=\linewidth]{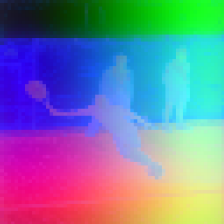}\par
    \vspace{1pt}{\centering\sffamily\footnotesize Features\par}}%
  \hspace*{0.015\textwidth}%
  \parbox[t]{0.837\textwidth}{\vspace{0pt}\captionsetup{skip=0pt}%
    \captionof{figure}{
    (a)~What each debiasing method removes from DINOv3-B's features and what it keeps. ALiBi is applied to DINO models only. Scores assume best configuration for each method.
    (b)~Change in keypoint matching (PCK@0.10) and in-context segmentation (mIoU) over no debiasing, averaged over the backbones, with INSID3 at each backbone's best $k$. 
    (c)~Rise in patch-position error against change in local geometry on PROPOSE. Local geometry is the mean of the rotation-error reduction (degrees) and of the local-$z$ and depth $R^2$ changes ($\times 100$).}
    \label{fig:teaser}}
\end{center}%
}]

{\renewcommand{\thefootnote}{\fnsymbol{footnote}}%
\footnotetext[1]{Equal contribution. Correspondence: \texttt{alexpv@create.aau.dk}, \texttt{jmal@create.aau.dk}}}

\begin{abstract}

Vision foundation models (VFMs) encode spatial information that supports geometric reasoning but may also induce undesirable positional shortcuts in semantic matching. Although several positional debiasing methods have been proposed, their effectiveness across architectures and downstream tasks remains insufficiently understood. We formalize positional decodability and systematically evaluate four representative debiasing methods (BFD, INSID3, RASA, and ALiBi-DINO) across five VFMs spanning four pretraining paradigms and three positional encoding schemes. We assess semantic segmentation and keypoint correspondence, and introduce PROPOSE, a controlled synthetic benchmark for jointly measuring positional decodability and geometric preservation. Our results reveal substantial model- and task-dependent trade-offs. At its best observed configuration, INSID3 improves DINOv3 by +3.4 mIoU and +5.7 PCK@0.10, while stronger positional removal can substantially degrade depth and orientation estimation. Linear and nonlinear probes further reveal distinct levels of residual positional information. Overall, our findings suggest that effective debiasing should suppress detrimental positional shortcuts without indiscriminately discarding spatial information.

\end{abstract}


\section{Introduction}
\label{sec:intro}

Vision Foundation Models (VFMs)~\cite{oquab2024dinov2, simeoni2026dinov3, zhai2023siglip, venkataramanan2026franca} have shown high level of performance on a wide range of visual tasks, ranging from image classification~\cite{2999134.2999257, he2016deep}, recognition~\cite{ren2015faster, redmon2016you}, segmentation~\cite{long2015fully, he2017mask}, and keypoint matching~\cite{lowe2004distinctive, sarlin2020superglue}. These tasks have direct applications to real-world scenarios, such as autonomous driving~\cite{karypidis2025dinoforesight} and medical diagnostics~\cite{Xu2024gigapath}. Recent VFMs built on ViT~\cite{dosovitskiy2021vit} backbones rely on positional encoding to induce patch order during feature extraction~\cite{pe-helps}. While positional encoding is essential for spatial awareness, it becomes a source of positional bias~\cite{Tian2025IdentifyingAM} in VFMs, where models rely on global spatial regions instead of semantics. This over-reliance on position hinders generalization and becomes a critical bottleneck when deploying VFMs to unconstrained real-world downstream tasks~\cite{yang2024emernerf}.

Despite recent efforts~\cite{fel2025rabbithull, cuttano2026insid3, venkataramanan2026franca, doshi2026bfd} to mitigate this issue, the literature lacks a formal definition of position bias and a unified framework to assess it. 
Moreover, existing approaches were introduced and evaluated on a narrow set of backbones, mostly from the DINO family: INSID3~\cite{cuttano2026insid3} on DINOv3~\cite{simeoni2026dinov3}, RASA on Franca~\cite{venkataramanan2026franca} and ALiBi-DINO~\cite{pawlowsky2026dinosaw} on DINO models, while BFD~\cite{doshi2026bfd} was proposed to analyse attention rather than to debias features.
However, DINOv2 and DINOv3 represent only a narrow subset of existing VFMs, which vary substantially in their pretext task, and positional encoding scheme. Consequently, we hypothesize that a single positional debiasing scheme is not uniformly effective across a wide range of VFMs.

To test this hypothesis and address these gaps, we formalize positional decodability and introduce a taxonomy of debiasing methods based on their intervention source (statistical or mechanistic) and removal recipe (feature projection, vector subtraction, or weight modification). 
Using representative methods from each category, we conduct a systematic analysis across five VFMs (DINOv3~\cite{simeoni2026dinov3}, DINOv2~\cite{oquab2024dinov2}, SigLIP2~\cite{tschannen2025siglip}, C-RADIOv4~\cite{ranzinger2026cradiov4}, and MAE~\cite{he2022masked}) that span three positional encoding schemes~\cite{pe-helps} (rotary~\cite{su2024roformer}, learned absolute and fixed sinusoidal) and four pretraining paradigms (self-distillation, contrastive, agglomerative and masked reconstruction).
Across eight semantic benchmarks (seven in-context segmentation and SPair-71k), the three local-geometry tasks of PROPOSE (Sec.~\ref{sec:propose}) and one positional task, we find that positional debiasing affects models unevenly (Fig. ~\ref{fig:teaser}). Self-distilled and agglomerative models gain the most on semantic tasks, RoPE-based DINOv3~\cite{simeoni2026dinov3} above all (up to $+5.7$ PCK@10 on SPair). The masked-reconstruction (MAE~\cite{he2022masked}) is largelly unaffected, and the contrastive model (SigLIP2~\cite{tschannen2025siglip}) loses up to 3.3 mIoU. Notably, no method removes nonlinearly decodable position: MLP patch-prediction errors on PROPOSE (0.53\%--12.06\% of the image with) remain well below the best constant (center) baseline prediction (38.3\%). Only BFD brings a linear probe to that level, and only for a probe trained on its calibration data. Our contributions are as follows:

\begin{itemize}
    \item We formalize linear and nonlinear positional decodability and organize existing debiasing approaches by their intervention sources and removal recipes (Sec.~\ref{sec:taxonomy}).
    \item We introduce PROPOSE, a controlled synthetic benchmark that jointly evaluates global positional decodability and local geometric preservation, revealing trade-offs between suppressing position and retaining information required for geometric reasoning (Sec.~\ref{sec:propose}).
    \item We show that across four debiasing methods and five VFMs, position suppression and semantic gains depend on the backbone, pretraining paradigm, and removal strength (Sect.~\ref{sec:analysis}).
\end{itemize}

\section{Preliminaries}
\label{sec:related}

\noindent\textbf{Positional encodings in VFMs.} Transformers are permutation-equivariant, so vision transformers must be told where each patch lies. Absolute encodings, fixed sinusoidal or learned vectors added to the patch embeddings, are used by ViT~\cite{dosovitskiy2021vit}, MAE~\cite{he2022masked}, DINO and DINOv2~\cite{caron2021emerging,oquab2024dinov2}, SigLIP2~\cite{tschannen2025siglip} and the RADIO family~\cite{ranzinger2024radio,ranzinger2026cradiov4}. Relative encodings instead bias the attention between two patches by their offset, through a learned table in Swin~\cite{liu2021swin} or a distance penalty in ALiBi~\cite{press2022train}, which ALiBi-DINO~\cite{pawlowsky2026dinosaw} brings to DINO. Rotary embeddings (RoPE)~\cite{su2024roformer}, used in EVA-02~\cite{fang2024eva} and DINOv3~\cite{simeoni2026dinov3}, rotate queries and keys so that attention depends only on relative offsets. Native-resolution designs, such as NaViT~\cite{dehghani2023navit}, NaFlex~\cite{tschannen2025siglip} and FlexViT~\cite{flexvit} resample these encodings to variable grids. Positional bias enters the models through these mechanisms (Sec.~\ref{sec:taxonomy}) and limit which methods can remove it (Sec.~\ref{sec:res_pe}).

\noindent\textbf{Positional Debiasing.} Positional bias was first documented in LLMs, which favour information at particular positions of a long sequence~\cite{ko2020look,liu2024lost}, and later in multimodal models~\cite{Tian2025IdentifyingAM}. In VFMs patch tokens encode their absolute position up to the last layer~\cite{doshi2026bfd,fel2025rabbithull,yang2024dvt}, which biases matching patches at the same location across images~\cite{cuttano2026insid3}. Most methods that remove it assume that position occupies a low-rank linear subspace of the feature space, in line with the linear representation hypothesis~\cite{kim2018tcav,fel2023craft}, and remove it as linear concept erasure does in language models~\cite{ravfogel2020inlp,belrose2023leace}. INSID3~\cite{cuttano2026insid3} estimates the subspace from the singular directions of a content-free image, and FoRIS~\cite{hu2026foris} adapts the strength of this removal to each reference and target pair; RASA~\cite{venkataramanan2026franca,ravfogel2020inlp}, iteratively regresses the patch coordinates and projects out the directions it uses; and the rabbit hull~\cite{fel2025rabbithull} removes a classifier of the grid cell and identify position attoms with sparse autoencoders~\cite{gao2025scaling}. 
Other methods do not remove a subspace. BFD~\cite{doshi2026bfd} factorizes the features with an ANOVA decomposition, averages content away over a dataset and subtracts the mean feature at each position; ALiBi-DINO~\cite{pawlowsky2026dinosaw} fine-tunes the encoder with relative attention biases instead of its absolute embedding; DVT~\cite{yang2024dvt} and FeatSharp~\cite{ranzinger2025featsharp} learn a denoiser with the positional component of each image from its transformed views; and EmerNeRF~\cite{yang2024emernerf} disentangles a scene learning a positional neural field.

Although individual positional debiasing approaches have been introduced, the literature lacks a systematic study that defines the global positional bias problem formally and benchmarks these methods under a unified framework. Our work addresses this gap with a formal definition of the problem inspired from linear concept erasure~\cite{belrose2023leace}, a taxonomy of positional debiasing strategies and an empirical benchmark across diverse VFM families.

\section{Problem set-up and unified framework}
\label{sec:taxonomy}

Given an input image $\X\in\R^{w\times h\times 3}$ and a vision transformer $f$ with patch size $\text{g}\times\text{g}$, where $\text{g}$ is a common divisor of $w$ and $h$, we split $\X$ into $p=wh/\text{g}^2$ patches $\X_1,\dots,\X_p$ with grid coordinates $\mathbf{u}_1,\dots,\mathbf{u}_p\in\mathbb{N}^2$, and obtain $\Z=f(\X)\in\R^{(p+m)\times d}$ output tokens: the patch features, followed by $m$ concatenated tokens, a class or summary token and register tokens~\cite{darcet2024registers} depending on the model. We write $\z_i^{(\ell)}\in\R^d$ for the feature of the $i$-th patch after block $\ell$, and $\z_i\in\R^d$ the output $i$-th patch feature. Suffix tokens have no grid position, so what follows concerns the patch features only, which are also the features that debiasing methods edit and that dense downstream tasks use.

\begin{figure}[t]
  \RawFloats
  \centering
  \includegraphics[width=\linewidth]{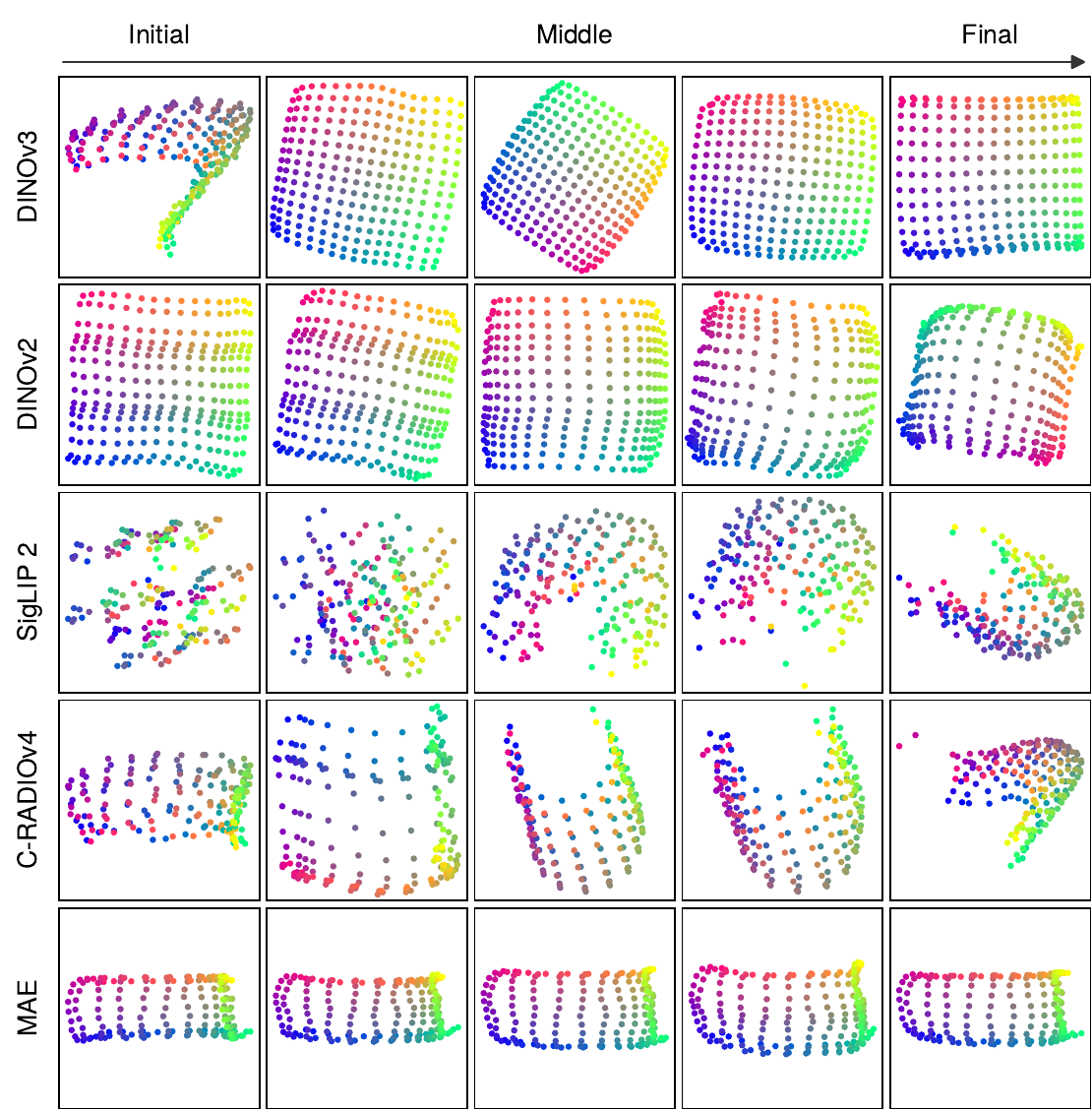}\par\vspace{4pt}\nointerlineskip
  \noindent\hspace*{0.0541\linewidth}%
  \parbox[t]{0.1835\linewidth}{\vspace{0pt}%
    \includegraphics[width=\linewidth]{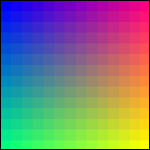}\par
    \vspace{1pt}{\centering\sffamily\footnotesize Position\par}}%
  \hspace*{0.0112\linewidth}%
  \parbox[t]{0.7498\linewidth}{\vspace{0pt}\captionsetup{skip=0pt}%
     \captionof{figure}{Positional bias in feature space. PCA of the first two principal components of the positional component from BFD~\cite{doshi2026bfd}. Points are the projected patch positions colored by their 2D grid location.}
    \label{fig:bfd_positional_pc12_5_layers}}
\end{figure}

\paragraph{How does position enter the feature space?}
\textit{Absolute} encodings add a vector $\boldsymbol{\pi}_i=\boldsymbol{\phi}(\mathbf{u}_i)\in\R^d$ to each patch embedding before the first block,
\begin{equation}
    \z_i^{(0)} = \mathbf{W}_{\mathrm{e}}\,\X_i + \boldsymbol{\pi}_i ,
    \label{eq:ape}
\end{equation}
with $\mathbf{W}_{\mathrm{e}}$ the patch embedding and $\boldsymbol{\phi}$ a learned matrix~\cite{oquab2024dinov2, tschannen2025siglip}, fixed sinusoids~\cite{he2022masked}, a randomly cropped learned matrix~\cite{ranzinger2024radio,ranzinger2026cradiov4}, or interpolated to the patch grid at other resolutions~\cite{dosovitskiy2021vit}. In these models position is thus additive in the residual stream from the start. 
\textit{Relative} encodings instead leave $\z_i^{(0)}=\mathbf{W}_{\mathrm{e}}\,\X_i$ free of position and act on the attention logit between patches $i$ and $j$,
\begin{equation}
    s_{ij} = \tfrac{1}{\sqrt{d_h}}\,(\mathbf{R}_{\mathbf{u}_i}\mathbf{q}_i)^\top\mathbf{R}_{\mathbf{u}_j}\mathbf{k}_j + b(\mathbf{u}_j-\mathbf{u}_i) ,
    \label{eq:rpe}
\end{equation}
either by rotating queries, $\mathbf{q}_i$, and keys, $\mathbf{k}_j$, with $\mathbf{R}_{\mathbf{u}}$, as rotary embeddings ~\cite{su2024roformer, simeoni2026dinov3}, or by adding a bias that depends on the offset between patches ~\cite{press2022train, pawlowsky2026dinosaw}.
One might expect ViTs with relative positional encoding features to carry no absolute position. 
In practice, both approaches carry a positional field~\cite{doshi2026bfd,fel2025rabbithull} whose first two principal components recover the 2D grid up to the last block (Fig.~\ref{fig:bfd_positional_pc12_5_layers}).

\paragraph{What does it mean to remove position?}
A \textit{global positional task} is any function $t:\{1,\dots,p\}\to\R^k$, where $k$ is the output dimension of task, e.g. predicting whether the patch lies in the left half of the image, its coordinates $\mathbf{u}_i$ or its one-hot grid cell; and denote by $\mathcal{G}$ the set of all of them. Given a dataset $\mathcal{D}$, we draw an image $\X\sim\mathcal{D}$ and a patch $i$ uniformly at random. We say that the encoder $f$ is \textit{positionally biased} on $\mathcal{D}$ if some predictor $h$ solves some task $t\in\mathcal{G}$ better than chance, i.e.\ better than the best constant $\mathbf{\lambda}$ prediction,
\begin{equation}
    \mathbb{E}\,\|h(\z_i)-t(i)\|^2 \;<\; \min_{\mathbf{\lambda}\in\R^k}\,\mathbb{E}\,\|\mathbf{\lambda}-t(i)\|^2 .
    \label{eq:biased}
\end{equation}
Conversely, $f$ is \textit{linearly debiased} on $\mathcal{D}$ if no affine predictor $h$ satisfies Eq.~\eqref{eq:biased} for any $t\in\mathcal{G}$, and \textit{nonlinearly debiased} if no predictor does~\cite{belrose2023leace}.
In practice only a finite set of tasks and predictors can be probed, in that case we say $f$ is debiased or not w.r.t. a finite set of global postion tasks.
Additionally, natural images contain correlations between semantic content and spatial location, potentially confounding positional probes: e.g. in a picture of the sea under the sky, even an encoder without any positional information might learn to predict that sky features are on the top part of the image and sea on the bottom. 
PROPOSE (Sec. \ref{sec:propose}) reduces these correlations by uniformly sampling object positions and orientations, so the probed content does not depend on position nor orientation. Its global positional task is the regression of the patch coordinates $\mathbf{u}_i$ with linear and mlp probing.
We call a debiasing method \emph{statistical} when it is calibrated on natural images, so that it also removes content confounders that correlate with position, and \emph{mechanistic} when it estimates position without natural images, from content-free inputs or by changing how position enters the weights. The class thus depends on the calibration data: BFD or RASA fitted on content-free images would be mechanistic. A fair comparison between the two families requires probing position on positionally uniform data such as PROPOSE.

\paragraph{What are the methods to remove \emph{where}?}
We evaluate four debiasing methods: three post-hoc methods, INSID3, BFD and RASA, which act on the features of any VFM, and ALiBi-DINO,
which fine-tunes the encoder. 
Table~\ref{tab:taxonomy} places them among the methods in the literature (Sec.~\ref{sec:related}) along two axes: the \textit{source}, statistical or mechanistic, and how they \textit{remove} position, either in feature space (by projecting out a positional subspace or by subtracting a vector) or in the model weights. It also lists what each method requires (fine-tuning, an auxiliary model, augmented views of single images, fitted predictors, dataset statistics, or neither data nor parameters).
The post-hoc methods we evaluate are affine maps of each feature,
\begin{equation}
    g(\z_i) = \mathbf{M}\,(\z_i-\mathbf{c}_i), 
    \label{eq:affine}
\end{equation}
usually followed by L2 norm. INSID3~\cite{cuttano2026insid3} projects out the top $n$ singular directions $\mathbf{B}\in\R^{d\times n}$ of the features of a content-free image, $\mathbf{M}=\mathbf{I}-\mathbf{B}\mathbf{B}^\top$ and $\mathbf{c}_i=0$; BFD~\cite{doshi2026bfd} subtracts the mean feature at each patch over a calibration dataset, $\mathbf{M}=\mathbf{I}$ and $\mathbf{c}_i=\mathbb{E}_{\mathcal{D}}[\z_i\mid i]$; and RASA~\cite{venkataramanan2026franca} regresses the coordinates $\mathbf{u}_i$ recursively and applies the product of the stage projections, $\mathbf{M}=\mathbf{P}_S\cdots\mathbf{P}_1$ and $\mathbf{c}_i=0$. \\
ALiBi-DINO~\cite{pawlowsky2026dinosaw} replaces the original positional encoding (absolute embeddings in DINOv2, RoPE in DINOv3) with ALiBi attention biases through fine-tuning. INSID3 and ALiBi-DINO are mechanistic, whereas BFD and RASA are statistical, since they rely on a calibration dataset of natural images.
By~\cite{belrose2023leace}, $f$ is linearly debiased on $\mathcal{D}$ exactly when the mean feature $\mathbb{E}_{\mathcal{D}}[\mathbf{z}_i \mid i]$ is the same at every position. Before the final normalization, BFD satisfies this by construction on its calibration set but the guarantee does not carry over to another dataset or to a nonlinear probe.

\begin{table}[t]
\centering
\caption{Taxonomy of positional debiasing methods organized by whether they target statistical or mechanistic debiasing (\emph{rows}) and by how they remove position (\emph{columns}): projecting the features, adding a vector to them, or changing the encoder weights. Parentheses indicate their requirements: (--) neither data nor model parameters, (D) dataset statistics, (F) predictors fitted on a dataset, (V) augmented views, (A) an auxiliary model, (T) fine-tuning. Bold indicates the methods evaluated in this work. Linear concept erasure methods indicated with *.}
\label{tab:taxonomy}
\scriptsize
\setlength{\tabcolsep}{1.5pt}
\begin{tabular}{@{}p{1.45cm}|p{2.3cm}|p{2.3cm}|p{1.92cm}@{}|}
& Projection & Vector & Weights \tabularnewline
\midrule
\raggedright Statistical & \raggedright \textbf{RASA} \cite{venkataramanan2026franca}~(F)\newline INLP* \cite{ravfogel2020inlp}~(F)\newline R-LACE* \cite{ravfogel2022rlace}~(F)\newline LEACE* \cite{belrose2023leace}~(D)\newline Rabbit~hull \cite{fel2025rabbithull}~(F)\newline Ch. pruning \cite{pawlowsky2026dinosaw}~(F) & \raggedright \textbf{BFD} \cite{doshi2026bfd}~(D) & -- \tabularnewline
\midrule
\raggedright Mechanistic & \raggedright \textbf{INSID3} \cite{cuttano2026insid3}~(--)\newline FoRIS \cite{hu2026foris}~(--) & \raggedright Aug. mean \cite{docherty2025upsamplingdinov2featuresunsupervised,cuttano2026insid3}~(V)\newline DVT \cite{yang2024dvt}~(V+A)\newline EmerNeRF \cite{yang2024emernerf}~(A)\newline FeatSharp \cite{ranzinger2025featsharp}~(V+A) & \raggedright \mbox{\textbf{ALiBi-DINO}} \cite{pawlowsky2026dinosaw}~(T) \tabularnewline
\bottomrule
\end{tabular}
\end{table}

\section{PROPOSE as probe for positional debias}
\label{sec:propose}

\begin{figure}[t]
  \centering
  \includegraphics[width=\columnwidth]{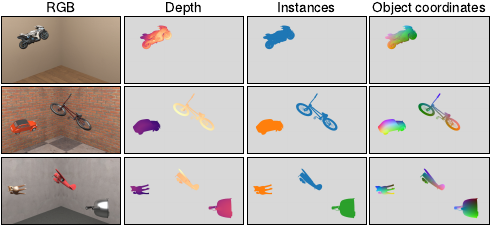}
  \caption{PROPOSE dataset examples. Scenes with one, two and three objects; the teapot in the last row is a held-out object. Depth is shown on object pixels only, near is bright, scaled per image.}
  \label{fig:propose_dataset}
\end{figure}

Removing positional information may also suppress features needed for local geometric reasoning. To study this trade-off we need a controlled environment with known ground-truth labels for local geometry properties of objects in scenes, free of content confounders that could leak position (Sec.~\ref{sec:taxonomy}). For that matter, we introduce PROPOSE, a 3D-rendered benchmark with uniformly sampled object positions and orientations (Fig.~\ref{fig:propose_dataset}). Scenes contain one to three objects in three content-free textured rooms viewed from a fixed camera and provide instance masks, metric depth, dense object coordinates, and 6-DoF poses. We use 36 Objaverse~\cite{deitke2023objaverse} objects (three instances from each of 12 categories), normalized in scale, and render 23,610 images, 20,108 to train the probes and 3,502 to test them. We probe just on object patches to avoid positional cues from the background. PROPOSE thus enables joint evaluation of positional decodability and geometric preservation on the same frozen representations.

\paragraph{Tasks and metrics.} 
Linear and MLP probes are trained on the frozen, debiased patch features of each backbone. They predict (i) each object's rotation in the camera frame from the mean feature over its mask (geodesic error in degrees); (ii) each object patch's $z$ coordinate in the object frame (local $z$) and its metric depth ($R^2$); and (iii) each patch's position on the feature grid (mean Euclidean error, in patches or in \% of the image width). Rotation, local $z$ and depth describe the object itself (local geometry); patch position is the global positional task. The goal is to measure how much linearly and nonlinearly decodable position a method removes and how much local geometry it preserves.
Training and evaluation use disjoint PROPOSE images of the same objects, the held-out objects of Fig.~\ref{fig:propose_dataset} are only part of evaluation.
 
\section{Experimental design}
\label{setup}
\paragraph{Backbones.}
We evaluate five vision backbones spanning four pretraining paradigms and three positional encoding schemes
DINOv3-B/16~\cite{simeoni2026dinov3} (self-distillation, RoPE),
DINOv2-B/14 with registers~\cite{oquab2024dinov2,darcet2024registers} (self-distillation, learned absolute PE), 
SigLIP2-B/16~\cite{tschannen2025siglip} (contrastive, learned absolute PE),
C-RADIOv4-SO400M~\cite{ranzinger2026cradiov4} (agglomerative multi-teacher distillation, learned absolute PE), and
MAE-B/16~\cite{he2022masked} (masked reconstruction, sin-cos absolute PE).
For each model, images are resized to $1024\times1024$ ($73\times73$ patches for patch size 14, $64\times64$ for patch size 16). We take the last-layer patch tokens, discard the CLS, summary and register tokens, and L2-normalise each patch feature before applying the debiasing methods, following the standard in-context segmentation and keypoint matching pipeline~\cite{cuttano2026insid3}.

\paragraph{Debiasing methods.}
We compare the four methods in bold in Table~\ref{tab:taxonomy}, following the original recipes except where noted.
INSID3~\cite{cuttano2026insid3} projects to the orthogonal of the top singular directions from a content-free input. We sweep removal fractions $k\in\{1,5,10,25,50,75\}\%$ of the 768 dimensions.
RASA~\cite{venkataramanan2026franca} removes $p\le 9$ learned planes, we retrain it for every backbone with the original recipe on PASCAL VOC 2012 train \cite{everingham2010pascal}.
ALiBi-DINO~\cite{pawlowsky2026dinosaw} finetunes DINO backbones on COCO-Stuff on two stages.
From BFD~\cite{doshi2026bfd} we take the content factor of its ANOVA decomposition and use it to debias, we subtract the per-position mean estimated on 5,000 COCO images.

\paragraph{Tasks.} We evaluate semantic, geometric, and positional tasks. 
Semantic evaluation includes one-shot in-context segmentation on seven benchmarks (mIoU): object level (COCO-20$^i$~\cite{lin2014coco,nguyen2019feature}, LVIS-92$^i$~\cite{gupta2019lvis,liu2024matcher}, Pascal-O, SPIN-O), part level (Pascal-P, SPIN-P) and cross-domain (iSAID-5$^i$~\cite{zamir2019isaid,yao2022isaid5i}, ISIC~\cite{codella2019isic,tschandl2018ham10000}, SUIM~\cite{islam2020suim}), where -O and -P are the object- and part-level settings of Pascal-Part~\cite{chen2014pascalpart,everingham2010pascal,liu2024matcher} and SPIN~\cite{myersdean2024spin,he2022partimagenet}; and keypoint matching on SPair-71k~\cite{min2019spair} (PCK@0.10). All methods use the same INSID3 segmentation pipeline~\cite{cuttano2026insid3}, enabling controlled comparisons of feature debiasing. 
\emph{Geometric and positional:} On PROPOSE (Sec.~\ref{sec:propose}), we train linear and two-layer MLP probes from scratch on frozen, debiased features to predict object orientation, per-patch depth, object-frame $z$, and each patch's grid position. 
All probes share the same architecture, training budget, and evaluation protocol across debiasing settings. Training and evaluation use disjoint PROPOSE images. We evaluate positional decodability and geometric preservation on held-out renderings, without assuming that performance generalizes to unseen object identities.

\section{Results}
\label{sec:analysis}
We organise the results as follows.
(i)~Does debiasing remove position at all (Sec.~\ref{sec:res_removal_positional_bias})?
(ii)~Does debiasing effect depend on the pretraining paradigm (Sec.~\ref{sec:res_training_paradigm})?
(iii)~Does it depend on the positional encoding (Sec.~\ref{sec:res_pe})?
(iv)~What does it cost on tasks that need geometry (Sec.~\ref{sec:res_downstream})?

\begin{figure}[t]
  \RawFloats
  \centering
  \includegraphics[width=0.98\linewidth]{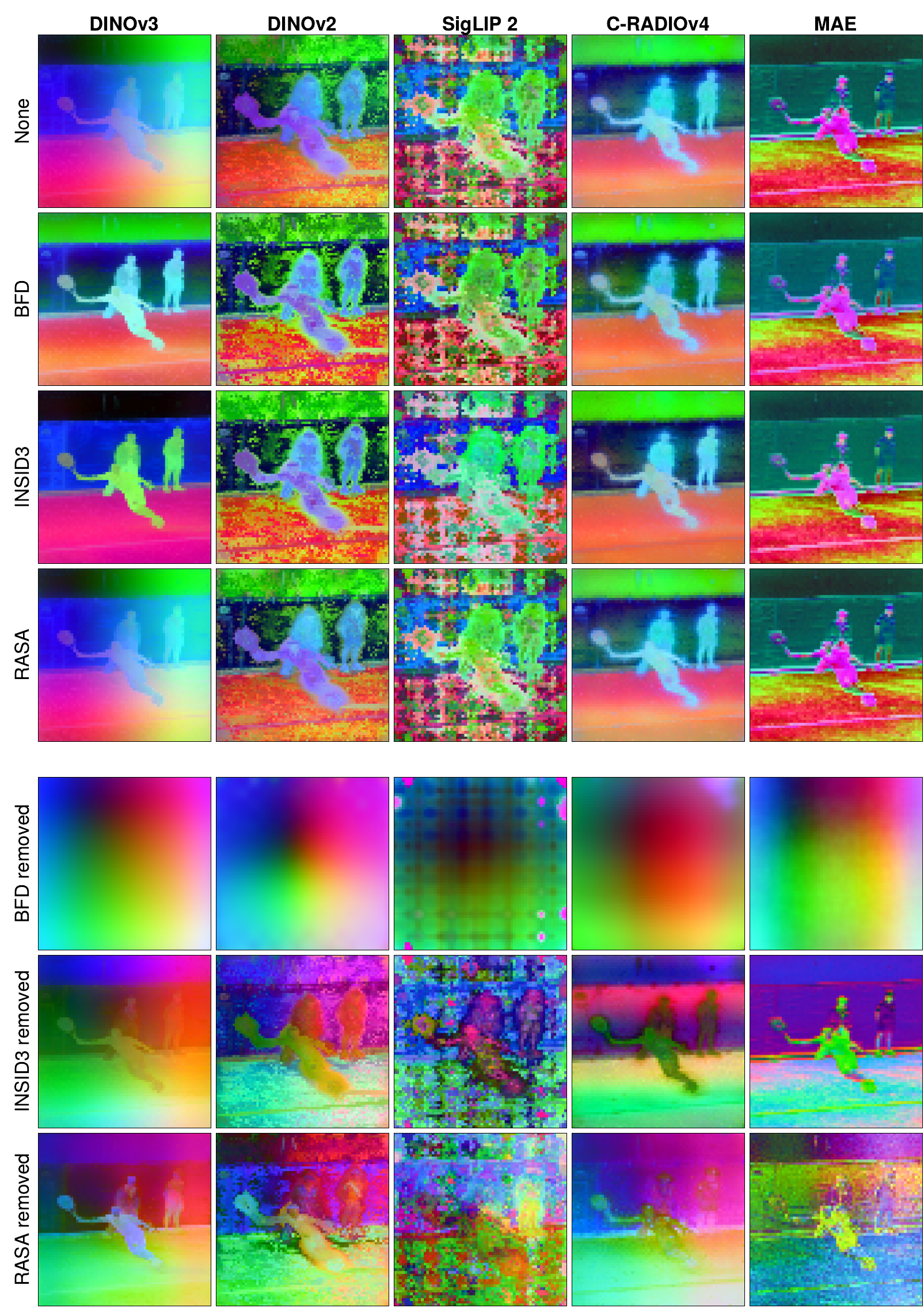}\par\vspace{3pt}
  \noindent\hspace*{0.0411\linewidth}%
  \parbox[c]{0.1869\linewidth}{%
    \includegraphics[width=\linewidth]{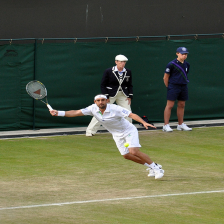}\par
    \vspace{1pt}{\centering\sffamily\footnotesize Input\par}}%
  \hspace*{0.0112\linewidth}%
  \parbox[c]{0.7589\linewidth}{\captionsetup{skip=0pt}%
    \captionof{figure}{What each method keeps and removes. Final-layer patch features after positional debiasing of each backbone for the input image, shown as their top three principal components in RGB, for each debiasing method (top) along with its removed space (bottom).}
    \label{fig:pca_kept_removed}}
\end{figure}

\subsection{Is position removed after debiasing?}
\label{sec:res_removal_positional_bias}

\begin{figure}[t]
  \centering
  \includegraphics[width=\linewidth]{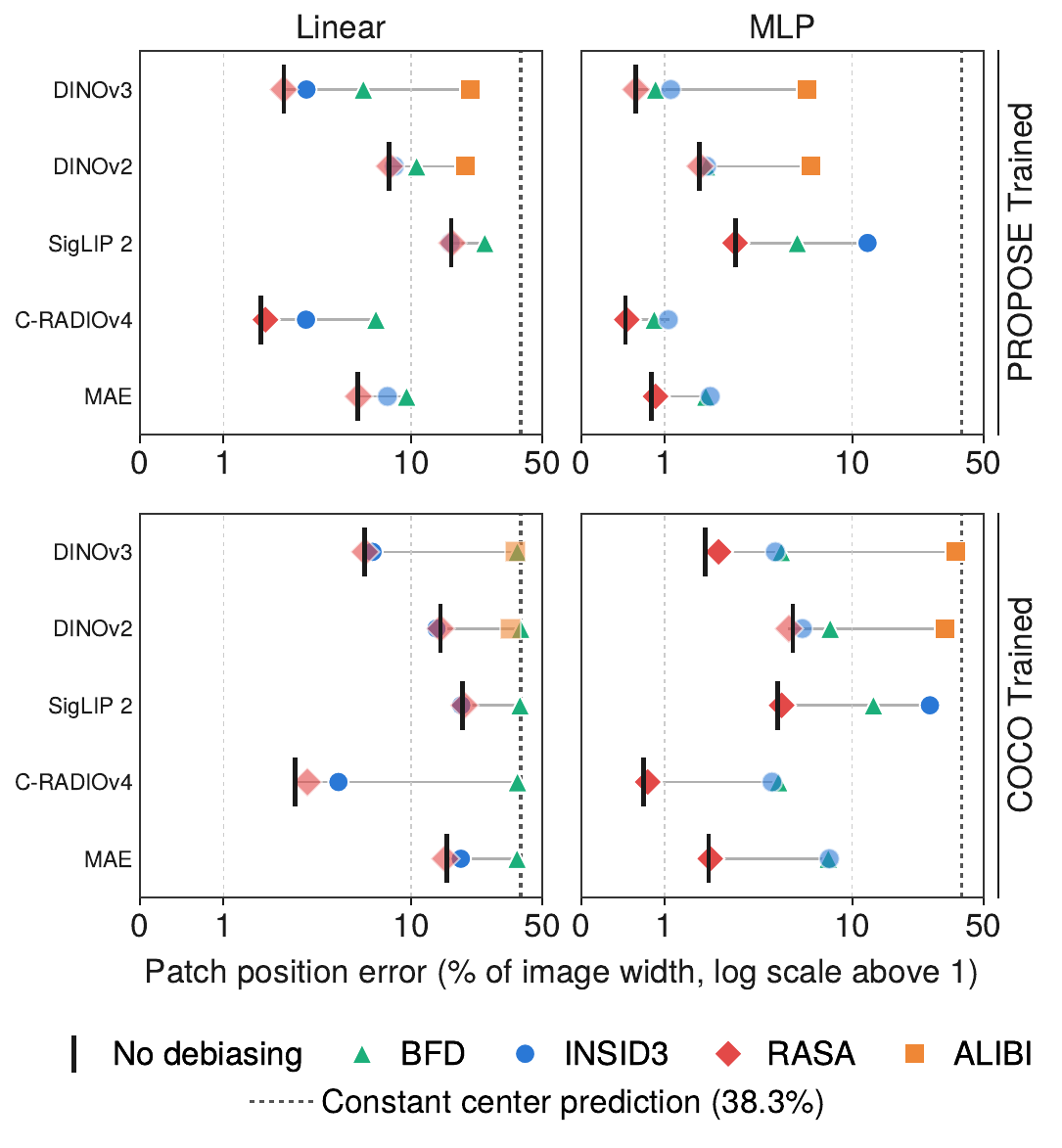}
  \caption{Error of linear and MLP  probes
  predicting each patch's position from debiased final-layer features, trained on PROPOSE
  (left) or COCO (right) and tested on PROPOSE. Higher error means better position
  debiasing; the dotted line shows constant (center) prediction performance.}
  \label{fig:position_by_pe_merged_narrow_base}
\end{figure}

Qualitatively, the smooth positional gradient in the PCA maps of Fig.~\ref{fig:pca_kept_removed} is visibly reduced after BFD and INSID3, most clearly on DINOv3. 
Probing gives a stricter picture (Fig.~\ref{fig:position_by_pe_merged_narrow_base}, Table~\ref{tab:paper-t3-best}). 
BFD brings a linear probe to the level of the constant prediction when the probe is trained on the data BFD was fitted on (COCO), but this does not transfer to PROPOSE, and nonlinear probes recover position in both settings. RASA is indistinguishable from the original models in every case.

\noindent\textbf{Linear position is reduced.}
Among the post-hoc methods BFD removes the most linearly decodable position: on PROPOSE its error grows by 1.9--5.3 patches across backbones. INSID3 has a weaker effect (0.4--1.5 patches) and RASA leaves the linear error unchanged ($\leq$0.1 patches). ALiBi-DINO removes the most (+12 and +7.6 patches).
 
\begin{figure*}[t]
  \centering
  \includegraphics[width=\textwidth]{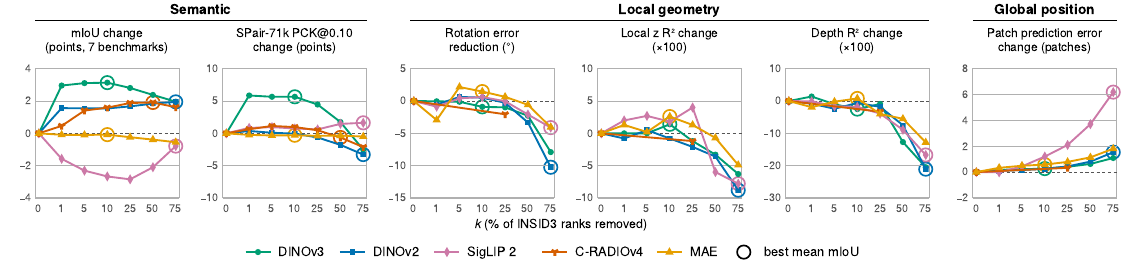}
  \caption{Effect of INSID3 removal strength across five vision backbones, relative to no debiasing. From left to right: segmentation mIoU, SPair-71k PCK@0.10, rotation-error reduction, local-z and depth R² changes (×100), and patch-position prediction-error change. Geometric and positional metrics use MLP probes. Positive changes indicate improved task performance or reduced positional decodability. Markers indicate the removal strength maximizing mean segmentation mIoU for each backbone.}
  \label{fig:paradigm_insid3}
\end{figure*}

\noindent\textbf{Nonlinear position is more persistent.}
Under an MLP probe, position stays decodable after every method. For the post-hoc methods the error grows by at most 0.6 patches, except on SigLIP 2 (BFD 1.7, INSID3 1.2), and for ALiBi-DINO by about 3 patches, far below the roughly 25 patches of the constant prediction. Only aggressive INSID3 removal ($k{=}75\%$, Fig.~\ref{fig:paradigm_insid3}) raises it further, to about 6 patches on SigLIP\,2.

Where global position is reduced the most, performance drops as well. On most tasks for ALiBi-DINO, and on segmentation for BFD and INSID3 on SigLIP 2 (Sec.~\ref{sec:res_downstream}). In these cases the methods damage the representation rather than isolate position.

\subsection{Does it depend on the pretraining paradigm?}
\label{sec:res_training_paradigm}

\begin{table}[t]
\centering
\caption{
Change relative to no debiasing for each method on DINOv3 (D3), DINOv2 (D2), MAE (M), SigLIP 2 (S) and C-RADIOv4 (R); ALiBi-DINO exists for D3 and D2 only. INSID3 uses $k{=}10\%$ on every backbone, RASA $S=9$ planes. mIoU: mean over the seven segmentation benchmarks; PCK@0.10 on SPair-71k. Geometry and position: linear (LP) and MLP probes on PROPOSE. Rotation: change in error in degrees (negative is better). Local $z$ and depth: change in $R^2$ $\times 100$ (positive is better). Patch position: change in prediction error in patches (positive means less decodable position).
}
\label{tab:paper-t3-best}
{\scriptsize\setlength{\tabcolsep}{1.5pt}\renewcommand{\arraystretch}{1.1}
\begin{tabular}{llcccccccccc}
\toprule[1.2pt]
\multicolumn{2}{c}{\multirow{3}{*}{Method}} & \multicolumn{2}{c}{\textbf{Semantic}} & \multicolumn{6}{c}{\textbf{Local geometry}} & \multicolumn{2}{c}{\shortstack{\textbf{Global}}} \\
\cmidrule(lr){3-4} \cmidrule(lr){5-10} \cmidrule(lr){11-12}
\multicolumn{2}{c}{} & \multirow{2}{*}{mIoU} & \multirow{2}{*}{PCK} & \multicolumn{2}{c}{Rot.\ err.} & \multicolumn{2}{c}{Local $z$ $R^2$} & \multicolumn{2}{c}{Depth $R^2$} & \multicolumn{2}{c}{Patch err.} \\
\cmidrule(lr){5-6} \cmidrule(lr){7-8} \cmidrule(lr){9-10} \cmidrule(lr){11-12}
\multicolumn{2}{c}{} &  &  & LP & MLP & LP & MLP & LP & MLP & LP & MLP \\
\midrule
\multirow{5}{*}{BFD} & D3 & \cellcolor{better2}+1.0 & \cellcolor{better4}+5.1 & \cellcolor{worse1}+0.3 & \cellcolor{better1}$-$0.2 & \cellcolor{worse3}$-$0.7 & \cellcolor{worse2}$-$0.7 & \cellcolor{better2}+1.0 & \cellcolor{better1}+0.5 & \cellcolor{better2}+2.2 & \cellcolor{better1}+0.1 \\
 & D2 & \cellcolor{better2}+1.3 & \cellcolor{better1}+0.9 & \cellcolor{worse2}+0.6 & \cellcolor{better1}$-$0.2 & \cellcolor{worse4}$-$1.0 & \cellcolor{worse3}$-$1.7 & \cellcolor{worse1}$-$0.5 & \cellcolor{worse1}$-$0.2 & \cellcolor{better2}+1.9 & \cellcolor{better1}+0.09 \\
 & M & \cellcolor{worse1}$-$0.5 & \cellcolor{worse1}$-$0.2 & \cellcolor{worse1}+0.01 & \cellcolor{worse4}+1.4 & \cellcolor{worse1}$-$0.2 & \cellcolor{better3}+1.5 & \cellcolor{worse4}$-$2.6 & \cellcolor{worse4}$-$3.0 & \cellcolor{better3}+2.7 & \cellcolor{better2}+0.5 \\
 & S & \cellcolor{worse4}$-$3.3 & \cellcolor{better1}+1.4 & \cellcolor{worse1}+0.3 & \cellcolor{better1}$-$0.2 & 0.0 & \cellcolor{better3}+1.6 & \cellcolor{better1}+0.2 & \cellcolor{worse2}$-$1.0 & \cellcolor{better4}+5.3 & \cellcolor{better4}+1.7 \\
 & R & \cellcolor{better2}+1.6 & \cellcolor{better1}+1.3 & \cellcolor{worse1}+0.07 & \cellcolor{better4}$-$1.6 & \cellcolor{better1}+0.2 & \cellcolor{worse1}$-$0.1 & 0.0 & \cellcolor{better4}+2.5 & \cellcolor{better3}+3.1 & \cellcolor{better1}+0.2 \\
\midrule[0.9pt]
\multirow{5}{*}{INSID3} & D3 & \cellcolor{better4}+3.4 & \cellcolor{better4}+5.7 & \cellcolor{worse4}+2.2 & \cellcolor{worse3}+0.9 & \cellcolor{worse4}$-$1.0 & \cellcolor{better3}+1.4 & \cellcolor{worse2}$-$0.7 & \cellcolor{worse4}$-$2.5 & \cellcolor{better1}+0.4 & \cellcolor{better1}+0.3 \\
 & D2 & \cellcolor{better2}+1.5 & \cellcolor{worse1}$-$0.05 & \cellcolor{worse2}+1.1 & \cellcolor{better2}$-$0.5 & \cellcolor{worse3}$-$0.7 & \cellcolor{worse2}$-$0.8 & \cellcolor{worse2}$-$1.3 & \cellcolor{worse1}$-$0.6 & \cellcolor{better1}+0.4 & \cellcolor{better1}+0.3 \\
 & M & \cellcolor{worse1}$-$0.03 & \cellcolor{worse1}$-$0.3 & \cellcolor{worse1}+0.03 & \cellcolor{better4}$-$1.5 & \cellcolor{worse3}$-$0.6 & \cellcolor{better4}+2.6 & \cellcolor{worse4}$-$2.6 & \cellcolor{better2}+0.8 & \cellcolor{better2}+1.5 & \cellcolor{better2}+0.6 \\
 & S & \cellcolor{worse3}$-$1.7 & \cellcolor{better1}+0.8 & \cellcolor{worse2}+0.8 & \cellcolor{better2}$-$0.6 & \cellcolor{worse4}$-$1.1 & \cellcolor{better3}+1.8 & \cellcolor{worse3}$-$1.7 & \cellcolor{worse3}$-$1.8 & \cellcolor{better1}+0.4 & \cellcolor{better3}+1.2 \\
 & R & \cellcolor{better2}+1.7 & \cellcolor{better1}+1.0 & \cellcolor{worse2}+0.8 & \cellcolor{worse1}+0.06 & \cellcolor{worse4}$-$1.0 & \cellcolor{worse1}$-$0.1 & \cellcolor{worse4}$-$2.6 & \cellcolor{better4}+2.5 & \cellcolor{better1}+0.7 & \cellcolor{better1}+0.2 \\
\midrule
\multirow{5}{*}{RASA} & D3 & \cellcolor{better2}+0.9 & \cellcolor{better1}+1.0 & \cellcolor{worse1}+0.09 & \cellcolor{better3}$-$0.8 & 0.0 & \cellcolor{worse2}$-$0.8 & \cellcolor{better1}+0.1 & \cellcolor{better1}+0.1 & 0.0 & 0.0 \\
 & D2 & \cellcolor{better1}+0.6 & \cellcolor{better1}+0.9 & \cellcolor{worse1}+0.07 & \cellcolor{worse1}+0.1 & 0.0 & \cellcolor{better1}+0.1 & \cellcolor{better1}+0.1 & \cellcolor{worse1}$-$0.6 & \cellcolor{better1}+0.02 & \cellcolor{better1}+0.01 \\
 & M & 0.0 & \cellcolor{worse1}$-$0.01 & \cellcolor{better1}$-$0.07 & \cellcolor{better3}$-$0.9 & 0.0 & \cellcolor{better4}+2.2 & \cellcolor{worse1}$-$0.1 & \cellcolor{worse2}$-$0.9 & \cellcolor{better1}+0.04 & \cellcolor{better1}+0.02 \\
 & S & \cellcolor{worse1}$-$0.01 & \cellcolor{worse1}$-$0.3 & \cellcolor{worse1}+0.03 & \cellcolor{better1}$-$0.1 & \cellcolor{better1}+0.1 & \cellcolor{better2}+1.3 & \cellcolor{worse1}$-$0.2 & \cellcolor{better1}+0.7 & \cellcolor{better1}+0.1 & 0.0 \\
 & R & \cellcolor{better1}+0.2 & \cellcolor{better1}+0.02 & \cellcolor{better1}$-$0.1 & \cellcolor{better2}$-$0.6 & 0.0 & \cellcolor{better1}+0.1 & \cellcolor{worse1}$-$0.1 & \cellcolor{better1}+0.6 & \cellcolor{better1}+0.07 & \cellcolor{better1}+0.02 \\
\specialrule{0.4pt}{\aboverulesep}{1pt}\specialrule{0.4pt}{0pt}{\belowrulesep}
\multirow{2}{*}{ALiBi} & D3 & \cellcolor{worse4}$-$8.9 & \cellcolor{worse2}$-$1.8 & \cellcolor{worse4}+14 & \cellcolor{worse4}+21 & \cellcolor{worse4}$-$10 & \cellcolor{worse4}$-$16 & \cellcolor{worse4}$-$12 & \cellcolor{worse4}$-$7.1 & \cellcolor{better4}+12 & \cellcolor{better4}+3.3 \\
 & D2 & \cellcolor{better2}+1.2 & \cellcolor{worse2}$-$1.9 & \cellcolor{worse4}+8.0 & \cellcolor{worse4}+15 & \cellcolor{worse4}$-$7.3 & \cellcolor{worse4}$-$13 & \cellcolor{worse4}$-$3.8 & \cellcolor{worse4}$-$8.8 & \cellcolor{better4}+7.6 & \cellcolor{better4}+2.9 \\
\bottomrule[1.2pt]
\end{tabular}}
\end{table}

\begin{figure*}[h]
  \centering
  \includegraphics[width=1.0\textwidth]{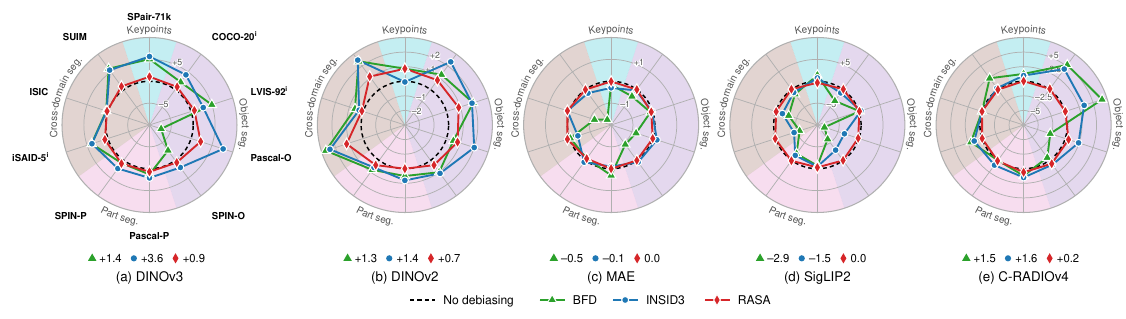}
  \caption{Change in semantic performance per benchmark for (a) DINOv3, (b) DINOv2, (c) MAE, (d) SigLIP\,2 and (e) C-RADIOv4 after debiasing with \textcolor{forestgreen}{BFD}, \textcolor{navyblue}{INSID3}, and \textcolor{red}{RASA}. The dashed circle is no debiasing. Numbers under each panel are the mean change over the ten spokes. DINOv3, DINOv2 and C-RADIOv4 improve, MAE is nearly unchanged, and SigLIP 2 loses performance with BFD and INSID3. 
  }
  \label{fig:radar_base}
\end{figure*}
\noindent\textbf{Self and Multi-distillation benefit the most.}
On DINOv3, every post-hoc method improves both semantic tasks, and INSID3 the most (+3.4 mIoU, +5.7 PCK@0.10).
C-RADIOv4 also gains (+1.6 to +1.7 mIoU), plausibly because it is distilled in part from DINOv3 and inherits its positional structure~\cite{ranzinger2024radio, ranzinger2026cradiov4} as seen also in Fig. \ref{fig:pca_kept_removed}.
 
\noindent\textbf{Masked reconstruction is unaffected.}
On MAE no method changes semantic performance by more than 0.5 points, although BFD and INSID3 do remove linear position (by 2.7 and 1.5 patches).
 
\noindent\textbf{Contrastive is hurt.}
On SigLIP\,2, BFD and INSID3 lower segmentation performance (by 3.3 and 1.7 mIoU) while slightly improving keypoint matching (+1.4 and +0.8 PCK).
BFD also removes the most linear position on this backbone (5.3 patches), so removing more position does not translate into better segmentation. 
We hypothesise that in language-supervised contrastive models the top singular directions and the per-patch mean carry semantic information that segmentation relies on, so removing them removes more than position. Consistent with this, the space removed by BFD on SigLIP 2 shows structured artifacts beyond a smooth positional field (Fig.~\ref{fig:pca_kept_removed}).
 

\subsection{Does the positional encoding matter?}
\label{sec:res_pe}

To approximate the effect of the positional encoding, we compare the two backbones that share a training paradigm: DINOv3 (RoPE) and DINOv2 (learned absolute embeddings). They also differ in training data, patch size and recipe, so the comparison is indicative only.

\begin{figure}
    \centering
    \includegraphics[width=\linewidth]{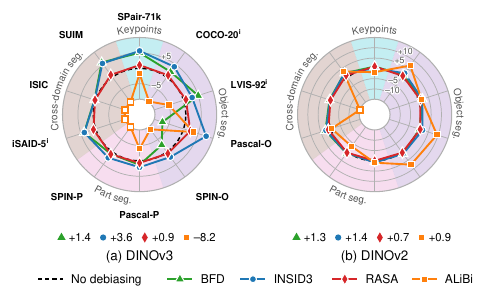}
    \caption{
    The weight-based method \textcolor{orange}{ALiBi} next to \textcolor{forestgreen}{BFD}, \textcolor{navyblue}{INSID3}, and \textcolor{red}{RASA} on (a) DINOv3 and (b) DINOv2. It collapses when it replaces RoPE and improves object segmentation when it replaces the absolute embedding. Numbers as in Fig.~\ref{fig:radar_base}.}
    \label{fig:d3-d2-with-alibi}
\end{figure}

\noindent\textbf{Replacing the encoding by fine-tuning is fragile.} ALiBi-DINO removes the most position on both backbones (Table~\ref{tab:paper-t3-best}: +12 and +7.6 patches for a linear probe, +3.3 and +2.9 for an MLP) but with opposite downstream effects (Fig.~\ref{fig:d3-d2-with-alibi}). On DINOv3, semantic and geometric performance collapse (-8.9 mIoU), which suggests that RoPE is harder to replace after pretraining than an absolute embedding. On DINOv2, the object-segmentation benchmarks that share images with the fine-tuning set improve, while the mean mIoU does not ($-0.7$) and keypoint matching and cross-domain segmentation drop. Weight-based debiasing therefore seems to need a recipe tailored to each positional encoding.

\noindent\textbf{Post-hoc removal works equally on both.}
BFD removes a similar amount of linear position from both backbones (2.2 vs.\ 1.9 patches), and so does INSID3 (0.4 vs.\ 0.4). RoPE does not hide position, the same probes recover it better from DINOv3 than from DINOv2, with and without debiasing (Fig.~\ref{fig:position_by_pe_merged_narrow_base}).
 
\noindent\textbf{But the benefit differs.}
For similar amounts of removed position, DINOv3 gains much more on keypoint matching than DINOv2 (BFD: +5.1 vs.\ +0.9 PCK; INSID3: +5.7 vs.\ $-$0.05). On in-context segmentation mIoU gains are closer in BFD (+1.0 vs.\ +1.3), while INSID3 keeps the performance gap (+3.4 vs.\ +1.5).
Position is thus no harder to remove in DINOv3, but removing it helps more, which suggests that its features rely on position more strongly (see also the gradient in Fig.~\ref{fig:pca_kept_removed}).

\noindent\textbf{Removal strength affects performance}
The two backbones also respond differently to the removal strength (Fig.~\ref{fig:paradigm_insid3}). DINOv3 peaks at $k$=1--10\% on both semantic tasks, at $k{=}75\%$ its mIoU gain shrinks to about +2 and its PCK falls below the baseline. DINOv2 gains +1.5 mIoU at $k{=}1\%$ and only about 0.4 more at $k{=}75\%$, where its PCK drops by about 3 points. Most of the gain on DINOv2 therefore comes from the first few directions, in line with the low-dimensional positional subspace reported in \cite{doshi2026bfd, fel2025rabbithull} and Fig.~\ref{fig:bfd_positional_pc12_5_layers}. At high $k$ INSID3 removes far more than position, at expense of geometry (Sec.~\ref{sec:res_downstream}).

\subsection{What does debiasing cost on downstream tasks?}
\label{sec:res_downstream}
 
\noindent\textbf{Semantic tasks.}
The effects of positional debiasing vary substantially across datasets and backbones (Fig.~\ref{fig:radar_base}). 
Overall, object segmentation benchmarks gain most in comparison to part segmentation. In cross-domain effect is mixed, SUIM and iSAID-5$^i$ improve slightly, while ISIC does not, possibly because skin lesions are mostly centred, so position is informative there. MAE and SigLIP\,2 lose performance on several benchmarks, indicating that debiasing methods remove essential information beyond pure postion. This is especially evidient Pascal-O and SPIN-O when using BFD, which fitted on COCO, we suspect it captured confounders from natural images and, when removed, lowers performance on other object and cross-domain segmentation. 
ALiBi-DINO shows the potential and the risk of weight-based debiasing (Fig.~\ref{fig:d3-d2-with-alibi}): the largest gains on object segmentation and the highest position removal (Table~\ref{tab:paper-t3-best}), at the expense of domains far from its fine-tuning set (ISIC) and with a strong dependence on how position enters the model (Sec.~\ref{sec:res_pe}).

\noindent\textbf{Local geometry.}
At the selected configurations (Tab.~\ref{tab:paper-t3-best}), post-hoc methods largely preserve geometric performance: rotation-error changes remain within 2.2$^\circ$, and local-z and depth R² changes within 0.03.
The changes are small but not neutral for INSID3, whose linear local-$z$ and depth $R^2$ decrease on all five backbones (by 0.006--0.026), and ALiBi-DINO loses 8--21$^\circ$ and 0.04--0.16 in $R^2$. The cost of post-hoc removal appears with stronger INSID3 removal (Fig.~\ref{fig:paradigm_insid3}): at $k{=}75\%$ on DINOv3 the MLP rotation error rises from 52.7$^\circ$ to 60.6$^\circ$ and depth $R^2$ drops from 0.74 to 0.53, with similar trends on DINOv2, SigLIP 2 and MAE. The setting that maximizes mIoU on DINOv2 ($k{=}75\%$) is therefore also the one that damages its geometry most.

\section{Discussion and Takeaways}
\label{sec:discussion}

\paragraph{Which debiasing method should one apply?}

Our findings reveal no universally optimal positional debiasing method. 
RASA gives modest gains and never changes a semantic score by more than one point, but removes almost no positional information.
INSID3 is the most versatile: it achieves the best average mIoU and, at high removal rates, the strongest nonlinear removal among the post-hoc methods, at a cost in geometry.
BFD achieves near-perfect linear removal in controlled settings, but struggles to generalize beyond its fitting conditions. 
ALiBi-DINO gives the highest gains on object segmentation, but depends largely on the backbone's positional encoding scheme. 
In terms of cost, INSID3 needs no fitting, BFD one pass over its calibration set and RASA a long iterative fit; at inference all three are one matrix product or one subtraction. ALiBi-DINO is the most expensive, since it requires fine-tuning and extra memory at inference.
Given this, we see INSID3 as the most flexible and usable method for positional debiasing.

\paragraph{How much of the feature space should be removed?}

We observe that removing more positional information does not reliably improve downstream performance. For most backbones, removing a small fraction of the feature space gives most of the semantic gain while largely preserving local geometry, and further removal brings little additional benefit. This suggests that positional bias is not simply a nuisance that can be removed at will, since part of it supports geometric tasks. 
We therefore suggest adapting the debiasing strength to the downstream task: keypoint matching peaks at low to moderate removal rates and declines at higher ones, even for DINOv2, whose segmentation mIoU keeps improving (Fig.~\ref{fig:paradigm_insid3}).

\paragraph{Should VFM features be debiased by default for downstream tasks?}
The benefit of debiasing depends strongly on the backbone and downstream task. Self-distilled and agglomerative models gain consistently on semantic tasks. Masked-image models are largely unaffected, and contrastive-based models, whose patches are aligned with language semantics, tend to lose performance. 
Since post-hoc debiasing with INSID3 or BFD is cheap and needs no training, we see it as a useful tool for downstream tasks built on the features of self-distilled and agglomerative VFMs.
Finding a universal debiasing method, one that identifies positional subspace across VFMs and leaves local geometry and semantics intact, remains an open problem.

\section{Limitations}
Our conclusions are restricted to the evaluated backbones, debiasing methods, and downstream protocols. PROPOSE reduces correlations between object content and location but does not eliminate all contextual cues. Probe-based measurements characterize accessible positional information without proving its complete removal. Furthermore, differences between backbone families cannot be attributed solely to positional encoding, and the computational costs of the methods are not evaluated under a unified timing protocol. Extending this analysis to additional tasks and controlled architectural comparisons remains future work.

\section{Conclusion}
\label{sec:conclusion}
We presented a unified analysis of positional debiasing across five vision foundation models, examining its effects on semantic performance, positional decodability, and geometric preservation. Through PROPOSE, we further evaluated the trade-off between removing global positional information and retaining local geometry. Our results show that the benefits of debiasing depend strongly on the backbone, method, and removal strength: moderate interventions can improve semantic correspondence, while aggressive removal may compromise geometric reasoning. These findings suggest that effective debiasing should suppress detrimental positional shortcuts without indiscriminately discarding spatial information.

\section*{Acknowledgement}
 This work was supported by Milestone Research Program at Aalborg University; the Spanish project PID2025-170489NB-I00 funded by MICIU/AEI/10.13039/501100011033 and FSE+ and by ICREA under the ICREA Academia programme; the Independent Research Fund Denmark under grant ID 10.46540/3105-00114B; and the Innovation Fund Denmark, Grant No. 2081-00001B.
 
\section*{LLM usage statement} 
We acknowledge the use of Claude (Anthropic) for manuscript language and grammar refinement, for code debugging and computational script assistance. It was not used to generate ideas, results or references. All generated outputs were critically reviewed, verified, and finalized by the authors, who take full responsibility for the contents of this work.
 

{
    \small
    \bibliographystyle{ieeenat_fullname}
    \bibliography{references}
}

\makeatletter
\renewcommand{\maketitlesupplementary}{%
  \newpage
  \onecolumn
  \begin{center}
    {\Large\textbf{\thetitle}}\\[0.5em]
    {\large Supplementary Material}\\[1em]
  \end{center}}
\makeatother

\maketitlesupplementary

\setcounter{tocdepth}{2}
\tableofcontents

\section{Additional details}

\subsection{Positional Encoding Mechanisms}

We expand on Eqs.~1 and ~2 of the main paper. 

\noindent
\textit{Absolute} ncodings add $\boldsymbol{\pi}_i=\boldsymbol{\phi}(\mathbf{u}_i)\in\R^d$, a function of the coordinates $\mathbf{u}_i\in\R^2$ of patch $i$ on the grid, to each patch embedding before the first block
\begin{equation}
\begin{aligned}
\z_i^{(0)} &= \mathbf{W}_{\mathrm{e}}\X_i + \boldsymbol{\phi}(\mathbf{u}_i),\\[2pt]
\boldsymbol{\phi}(\mathbf{u}) &=
\begin{cases}
\mathcal{I}_{\mathbf{P}}(\mathbf{u}) & \text{\small learned},\\
\big[\sin(\omega_k u_a),\cos(\omega_k u_a)\big]_{k,a} & \text{\small sin-cos},\\
\mathcal{I}_{\mathbf{P}}(\mathbf{s}\odot\mathbf{u}+\mathbf{t}),\ (\mathbf{s},\mathbf{t})\sim\mathcal{C} & \text{\small CPE},
\end{cases}
\end{aligned}
\label{eq:ape_full}
\end{equation}
with $u_a$ the coordinate along axis $a\in\{1,2\}$, $\omega_k$ fixed frequencies, and $\mathcal{I}_{\mathbf{P}}(\mathbf{u})$ a learned table $\mathbf{P}\in\R^{G\times G\times d}$ read at the image-normalized coordinates of $\mathbf{u}$ and interpolated when the patch grid differs from $G\times G$~\cite{dosovitskiy2021vit}. In CPE, $\mathcal{C}$ is the distribution of random crops of the table used during training, with scale $\mathbf{s}=\mathbf{1}$ and shift $\mathbf{t}=\mathbf{0}$ at test time~\cite{ranzinger2024radio}. DINOv2~\cite{oquab2024dinov2} and SigLIP2~\cite{tschannen2025siglip} learn $\mathbf{P}$, MAE~\cite{he2022masked} uses fixed sinusoids and C-RADIOv4~\cite{ranzinger2026cradiov4} uses CPE.

\noindent
\textit{Relative} encodings act on the attention logit between patches $i$ and $j$, in each head $h$,
\begin{equation}
\begin{aligned}
s^{h}_{ij} &= \tfrac{1}{\sqrt{d_h}}(\mathbf{R}_{\mathbf{u}_i}\mathbf{q}_i)^\top\mathbf{R}_{\mathbf{u}_j}\mathbf{k}_j + b_h(\boldsymbol{\delta}_{ij}),\\[2pt]
\big(\mathbf{R}_{\mathbf{u}},\; b_h(\boldsymbol{\delta})\big) &=
\begin{cases}
\big(\operatorname{diag}_k\mathbf{R}(\boldsymbol{\theta}_k^\top\mathbf{u}),\; 0\big) & \text{\small RoPE},\\[2pt]
\big(\mathbf{I},\; -m_h\|\boldsymbol{\delta}\|\big) & \text{\small ALiBi},
\end{cases}
\end{aligned}
\label{eq:rpe_full}
\end{equation}
with $\boldsymbol{\delta}_{ij}=\mathbf{u}_j-\mathbf{u}_i$ the offset between the two patches. Rotary encodings (RoPE~\cite{su2024roformer}) rotate queries and keys by $\mathbf{R}_{\mathbf{u}}$, a block-diagonal matrix of $2\times2$ rotations $\mathbf{R}(\alpha)$ whose $k$-th block turns by the angle $\boldsymbol{\theta}_k^\top\mathbf{u}$: in the axial variant $\boldsymbol{\theta}_k=\omega_k\mathbf{e}_{a_k}$, so the block rotates with the coordinate along one axis $a_k\in\{1,2\}$ at a fixed frequency $\omega_k$, and in the mixed variant $\boldsymbol{\theta}_k\in\R^2$ is learned~\cite{heo2024rotary}. ALiBi~\cite{press2022train, fuller2023croma} leaves queries and keys untouched and adds a penalty linear in the distance between the two patches, with a slope $m_h>0$ per head. DINOv3~\cite{simeoni2026dinov3} uses axial RoPE and ALiBi-DINO~\cite{pawlowsky2026dinosaw} the ALiBi bias.

\subsection{Positional Debiasing Methods}
\paragraph{Post-hoc methods.}
The three post-hoc methods are instances of Eq.~4, $g(\z_i)=\mathbf{M}(\z_i-\mathbf{c}_i)$, usually followed by L2 normalization.

\noindent
\textit{INSID3}~\cite{cuttano2026insid3} passes a content-free image through the encoder, takes the top $n$ right singular vectors $\mathbf{B}\in\R^{d\times n}$ of its $p\times d$ feature matrix, and projects them out: $\mathbf{M}=\mathbf{I}-\mathbf{B}\mathbf{B}^\top$, $\mathbf{c}_i=\mathbf{0}$. It needs no dataset and removes the same subspace at every patch.

\noindent
\textit{BFD}~\cite{doshi2026bfd} splits each feature into a layer, a positional and a content factor, estimated on a calibration dataset $\mathcal{D}$,
\begin{equation}
    \z_i = \boldsymbol{\mu}_{\mathrm{L}} + \boldsymbol{\mu}_i + \boldsymbol{\kappa}_i,
    \qquad
    \boldsymbol{\mu}_{\mathrm{L}}=\mathbb{E}_{\mathcal{D}}[\z_i],
    \qquad
    \boldsymbol{\mu}_i=\mathbb{E}_{\mathcal{D}}[\z_i\mid i]-\boldsymbol{\mu}_{\mathrm{L}},
    \label{eq:bfd_factors}
\end{equation}
with $\boldsymbol{\kappa}_i$ the remainder, and $\mathbf{M}=\mathbf{I}$. \textit{BFD}, benchmarked in the main paper, keeps only the content factor, $\mathbf{c}_i=\boldsymbol{\mu}_{\mathrm{L}}+\boldsymbol{\mu}_i=\mathbb{E}_{\mathcal{D}}[\z_i\mid i]$. \textit{BFD-pos}, which we add here as an ablation (Tab.~\ref{tab:bfd_layer}), removes only the positional factor and keeps layer and content, $\mathbf{c}_i=\boldsymbol{\mu}_i$. BFD is the only method whose correction depends on the patch, and it is tied to the patch grid it was calibrated on.

\noindent
\textit{RASA}~\cite{venkataramanan2026franca} proceeds in $S$ stages. At stage $s$ it fits a linear regressor of the coordinates $\mathbf{u}_i$ on the current features, orthonormalizes its two weight vectors into $\mathbf{W}_s\in\R^{d\times2}$ and removes them, $\mathbf{P}_s=\mathbf{I}-\mathbf{W}_s\mathbf{W}_s^\top$, so that $\mathbf{M}=\mathbf{P}_S\cdots\mathbf{P}_1$ and $\mathbf{c}_i=\mathbf{0}$. It removes at most $2S$ directions, chosen for a single task, the regression of $\mathbf{u}_i$.

\paragraph{Fine-tuning.}
ALiBi-DINO~\cite{pawlowsky2026dinosaw} replaces the original positional encoding (absolute embeddings in DINOv2, rotary encodings in DINOv3) with the ALiBi bias of Eq.~\eqref{eq:rpe_full} and fine-tunes the encoder.

\subsection{Vision Foundation Models}

We select backbones that vary the training objective and the positional encoding independently (Tab.~\ref{tab:models}): DINOv2 and DINOv3 share the objective but differ in encoding, DINOv2 and SigLIP\,2 share a learned absolute encoding but differ in objective, and MAE and C-RADIOv4 add masked reconstruction and multi-teacher distillation.

\begin{table*}[h]
\centering
\small
\begin{tabular}{l l l l l}
\toprule
Model & Objective & Positional encoding & Backbones & Parameters \\
\midrule
MAE & Masked reconstruction & Sin-cos absolute & B/16 & 86M \\
\midrule
DINOv2 (with registers) & Self-distillation & Learned absolute & B/14 & 86M \\
DINOv3 & Self-distillation & RoPE & B/16 & 86M \\
DINO-ALiBi & Self-distillation & ALiBi & -- & -- \\
\midrule
SigLIP 2 & Contrastive + captioning & Learned absolute & B/16 & 93M \\
\midrule
C-RADIOv4 & Multi-teacher distillation & Cropped (CPE) & SO400M/16 & 431M \\
\bottomrule
\end{tabular}
\caption{Evaluated vision foundation models, grouped by training objective. The set varies the objective and the positional encoding independently, so that their effects on positional bias can be separated.}
\label{tab:models}
\end{table*}

\subsection{Evaluated Tasks}
\begin{table*}[t]
\centering
\small
\begin{tabular}{l l p{0.36\columnwidth}}
\toprule
Dataset & Task & Images \\
\midrule
\multicolumn{3}{l}{\textit{Semantic tasks}} \\
COCO-20$^i$~\cite{lin2014coco,nguyen2019feature} & Semantic seg. & Everyday cluttered scenes \\
LVIS-92$^i$~\cite{gupta2019lvis,liu2024matcher} & Semantic seg. & COCO scenes, long-tailed classes \\
Pascal-Part~\cite{chen2014pascalpart,everingham2010pascal,liu2024matcher} & Part seg.; hierarchical (object, part, side) & Natural photos of animals, people, vehicles, indoor objects \\
SPIN~\cite{myersdean2024spin,he2022partimagenet} & Hierarchical  & Object-centric ImageNet photos \\
 &  (object, super-category, part, subpart) & Object-centric ImageNet photos \\
iSAID-5$^i$~\cite{zamir2019isaid,yao2022isaid5i} & Semantic seg. & Aerial images, small dense objects \\
ISIC~\cite{codella2019isic,tschandl2018ham10000} & Lesion seg. & Dermoscopic skin lesions \\
Lung~\cite{candemir2014lung,jaeger2014chestxray} & Organ seg. & Chest X-rays \\
SUIM~\cite{islam2020suim} & Semantic seg. & Underwater scenes \\
SPair-71k~\cite{min2019spair} & Keypoint matching & Object pairs, large viewpoint change \\
\midrule
\multicolumn{3}{l}{\textit{Geometric tasks}} \\
PROPOSE (ours) & Object pose, relative pose and depth est. & Synthetic: 1--3 Objaverse objects in textured rooms, unseen test objects \\
\bottomrule
\end{tabular}
\caption{Benchmarks. Segmentation is in-context with one reference image (mIoU); hierarchical benchmarks segment every level on the full image. SPair-71k uses PCK@0.10. On Crosposaur-v4, linear and MLP probes on frozen features predict object rotation, relative pose and per-patch depth, for seen and unseen objects. ISIC and Lung follow the cross-domain protocol of~\cite{lei2022patnet}.}

\label{tab:datasets}
\end{table*}

\paragraph{In-context Segmentation.}
Given a reference image $I_r$ with a binary mask $M_r$ of a semantic concept (an object, a part or an instance), and a target image $I_t$ showing the same concept, the task is to predict the target mask $\hat{M}_t$ from this single example. The task is single-shot, where we do not fine-tune or use any auxiliary model. Both images are encoded into patch features $\z_r(\mathbf{p})$ and $\z_t(\mathbf{p})$. 
Following INSID3~\cite{cuttano2026insid3}, target patches are first matched to the reference mask. We then groups these patches using agglomerative clustering of $\z_t$, and the clusters most similar to the reference concept form $\hat{M}_t$. No parameters are trained. We report mIoU between $\hat{M}_t$ and the ground-truth mask $M_t$, averaged over classes and then over folds.

\paragraph{Semantic Correspondence.}
Given a source image $I_s$ and a target image $I_t$ showing objects of the same category, the task is to find, for a query keypoint $\mathbf{p}_s$ in $I_s$, the location $\mathbf{p}_t$ in $I_t$ that depicts the same semantic part, such as the front-left leg of a chair.
For each query, a local feature descriptor $\z_s(\mathbf{p}_s) \in \R^d$ is extracted via interpolation from the lower-resolution (debiased) feature map, and likewise $\z_t(\mathbf{p})$ for every location $\mathbf{p}$ of the target. Each image pair comes with a sparse set of ground-truth correspondences $E = \{(\mathbf{p}_s^i, \mathbf{p}_t^i)\}_{i=1}^K,$
where $K$ is the number of annotated keypoints of the pair. The match between points is done in pairs with highest cosine similarity.
Following INSID3~\cite{cuttano2026insid3}, we report PCK@0.10.

\paragraph{Local Geometry Prediction.}
Given an image $I$ of a PROPOSE scene with objects $o = 1, \dots, O$, the task is to read their 3D geometry from the (debiased) patch features $\z(\mathbf{p})$. For rotation, each object is described by the mean of its patch features $\bar{\z}_o$, from which a probe predicts the object's rotation relative to the camera, $R_o \in SO(3)$. For geometry, a probe predicts, for each object patch $\mathbf{p}$, its depth $d(\mathbf{p})$ and its 3D coordinates $\mathbf{x}(\mathbf{p}) \in \R^3$ in the object's own frame. For each task, we train a linear probe (ridge regression) and a two-layer MLP probe 
for every debiasing setting on the PROPOSE training scenes, and evaluate them on all test scenes. We report the rotation error in degrees, the geodesic angle between $\hat{R}_o$ and $R_o$, and $R^2$ for depth and for the $z$ object coordinate.

\paragraph{Global Position Prediction.}
The task is to recover a patch's absolute position from its feature alone. For every patch $\mathbf{p}$, on an object or on the background, a probe predicts its normalized grid location $\mathbf{c}(\mathbf{p}) \in [0,1]^2$ from $\z(\mathbf{p})$ (where $\z(\mathbf{p})$ is patch features). We train a linear and a two-layer MLP probe from scratch for each debiasing setting, and report the mean distance $\lVert \hat{\mathbf{c}}(\mathbf{p}) - \mathbf{c}(\mathbf{p}) \rVert$ to the true location, in \% of the image width. Here, a \emph{higher} error is better as it means debiasing has removed absolute position from the features.

\section{PROPOSE Dataset}

\subsection{Description}

\begin{figure*}[h]
  \centering
  \includegraphics[width=0.9\textwidth]{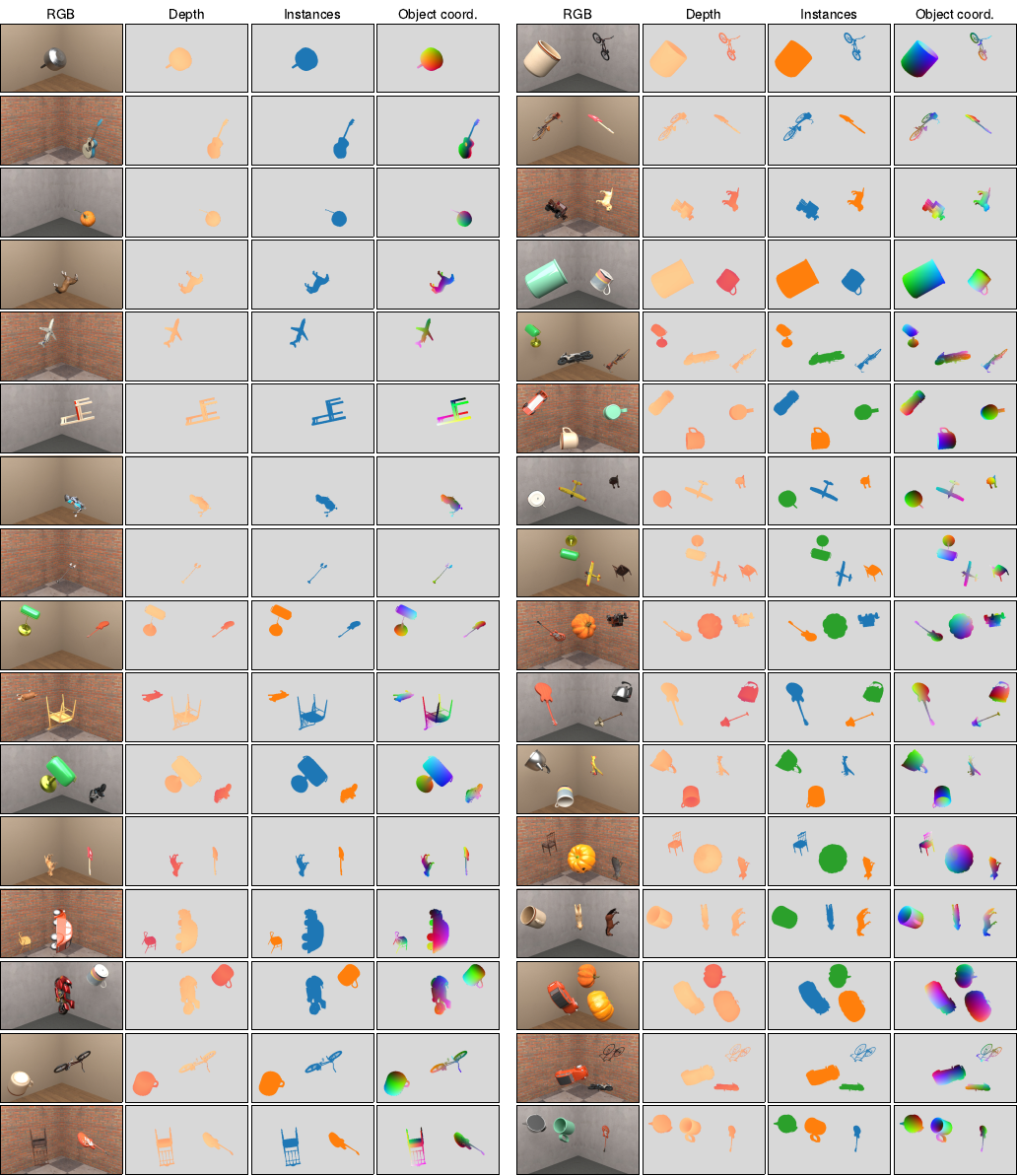}
  \caption{PROPOSE examples. Each scene shows the RGB image and its labels: metric depth (near objects bright),
    instance masks, and dense object-frame coordinates (local $x, y, z$ as RGB). Scenes contain one, two or three
    of 36 objects (12 categories) floating in one of three rooms, photographed by a fixed camera.}
  \label{fig:propose_examples}
\end{figure*}

\paragraph{Construction.} We take 36 Objaverse~\cite{deitke2023objaverse} objects, three instances each of 12 categories, and scale them to the same size, so size carries no category information. They float in three textured rooms and are rendered by one fixed camera at $2560\times1440$. Each image shows one, two or three objects. Rotations are uniform over $SO(3)$ and object centres are uniform in image position and in depth. Objects never touch the room, never leave the frame and never occlude each other. Every image comes with metric depth, instance masks, dense object-frame coordinates and the 6-DoF pose of every object; multi-object images also give the relative pose of every pair (Fig.~\ref{fig:propose_examples}). All labels come from a separate render pass, so they match the poses exactly.

\paragraph{Splits.} The 23,610 images are split by object. One instance each of car, dog and teapot is held out; their categories are still seen in training through the other two instances. Every image that shows a held-out object belongs to the unseen test split. We hold out 10\% of the remaining images, with a fixed seed, as the seen test split.

\clearpage
\subsection{Dataset examples}

\clearpage

\subsection{Object Sources and Licenses}
\begin{table*}[h]
\centering
\small
\setlength{\tabcolsep}{4pt}
\begin{tabular}{llp{6.2cm}ll}
\toprule
Object & Category & Source model (Sketchfab) & Author & License \\
\midrule
car\_0 & car & \href{https://sketchfab.com/3d-models/25c6874d173a4f6ca63e150bbd505686}{Smart ForTwo w451 Low poly model} & DanielZhabotinsky & CC-BY~4.0 \\
car\_1 & car & \href{https://sketchfab.com/3d-models/35bf247a88ce49c2a2be1af65279e374}{Laytonmobile (Professor Layton Car)(Citroen 2CV)} & KidpaddleetcieGlin & CC-BY~4.0 \\
car\_2$^\dagger$ & car & \href{https://sketchfab.com/3d-models/b9608ee3137a447d84d43184411ce28a}{BootLegger Hot Rod} & edcmwils & CC-BY~4.0 \\
\addlinespace[1pt]
horse\_0 & horse & \href{https://sketchfab.com/3d-models/725065392aad4b04b7a172f8cd965497}{HORSE [DRAFT HORSE]} & VapTor & CC-BY~4.0 \\
horse\_1 & horse & \href{https://sketchfab.com/3d-models/1483a55c785d4379a25441681153cfce}{The horse} & carlosvillalba & CC-BY~4.0 \\
horse\_2 & horse & \href{https://sketchfab.com/3d-models/b41057bfd40741e8a844102958a8c6d8}{Untitled} & megananda2005 & CC-BY~4.0 \\
\addlinespace[1pt]
chair\_0 & chair & \href{https://sketchfab.com/3d-models/c5f49f97856c461a8192fb950ce23540}{Chair} & eucocker & CC-BY~4.0 \\
chair\_1 & chair & \href{https://sketchfab.com/3d-models/d2785b57e7da45858f2fe8bf4dedd68d}{Chair} & zhousongjiang & CC-BY~4.0 \\
chair\_2 & chair & \href{https://sketchfab.com/3d-models/7e46ca9ebbb24affa9ac348886481dbe}{AS\_Chair} & DUCK\_THE\_KILLER & CC-BY~4.0 \\
\addlinespace[1pt]
guitar\_0 & guitar & \href{https://sketchfab.com/3d-models/d45111cbe4d84c9bbf37784bc140dca3}{Designer Guitar} & Raffey & CC-BY~4.0 \\
guitar\_1 & guitar & \href{https://sketchfab.com/3d-models/c5897bfaa1fd435ab7bf37741b302625}{Electric Guitar} & beagleknight & CC-BY~4.0 \\
guitar\_2 & guitar & \href{https://sketchfab.com/3d-models/fbfb1afedd524bde9c6824c6b94ed709}{Guitar} & sininyoursoul & CC-BY~4.0 \\
\addlinespace[1pt]
mug\_0 & mug & \href{https://sketchfab.com/3d-models/543c9a06fc8f47648f440b2c36b354d0}{"Włocławek" mug from the house of Szymon Kluger} & WirtualneMuzeaMalopolski & CC-BY~4.0 \\
mug\_1 & mug & \href{https://sketchfab.com/3d-models/2b3e80b25a434b15b31cd5078b7f059a}{Mini Mug} & gbertranjimenez & CC-BY~4.0 \\
mug\_2 & mug & \href{https://sketchfab.com/3d-models/6543aaad61124f99a2296099a7f56748}{Mug} & hasifzainal & CC-BY~4.0 \\
\addlinespace[1pt]
airplane\_0 & airplane & \href{https://sketchfab.com/3d-models/bbff3790fd444704a722f46f80dde018}{Lockheed Vega} & helijah & CC-BY~4.0 \\
airplane\_1 & airplane & \href{https://sketchfab.com/3d-models/d289352ec15449b285d6c94f6176060b}{bac111} & manilov.ap & CC-BY~4.0 \\
airplane\_2 & airplane & \href{https://sketchfab.com/3d-models/7c0ba25cfd4947d88b34f7eb488fcf1b}{Yak12} & manilov.ap & CC-BY~4.0 \\
\addlinespace[1pt]
motorcycle\_0 & motorcycle & \href{https://sketchfab.com/3d-models/38404e2077ca4b209cd2f1db30541b94}{Motorcycle} & animanyarty & CC-BY~4.0 \\
motorcycle\_1 & motorcycle & \href{https://sketchfab.com/3d-models/91979ad79916460d92c7697464f2b5f4}{HCR2 Superbike} & oakar258 & CC-BY~4.0 \\
motorcycle\_2 & motorcycle & \href{https://sketchfab.com/3d-models/95a107fee2ab41bdb6e21bac72741781}{Motorcycle SZH2I2 Procedural Reshade Ver.} & chambersu1996 & CC-BY~4.0 \\
\addlinespace[1pt]
pumpkin\_0 & pumpkin & \href{https://sketchfab.com/3d-models/dcedf982e8874a03b5df3a8c187616a5}{Pumpkin} & Batuhan13 & CC-BY~4.0 \\
pumpkin\_1 & pumpkin & \href{https://sketchfab.com/3d-models/ff993f2a369240ec94bf52612c964bb8}{Pumpkin} & KattyLi & CC-BY~4.0 \\
pumpkin\_2 & pumpkin & \href{https://sketchfab.com/3d-models/30e40711b548419c97934965f7c7213c}{Ramsgate Ranch Long Stem Pumpkin} & NickNaglich & CC-BY~4.0 \\
\addlinespace[1pt]
dog\_0 & dog & \href{https://sketchfab.com/3d-models/2beaf073b9de4d499d24f799865a59d0}{Doge} & kitsuneko\_3d & CC-BY~4.0 \\
dog\_1 & dog & \href{https://sketchfab.com/3d-models/85229c525ded401ca3a1456e1f238758}{Dog V1 L2 Model} & Mohan355634gh & CC-BY~4.0 \\
dog\_2$^\dagger$ & dog & \href{https://sketchfab.com/3d-models/c758b067bebd454da3cae34b621025a3}{Gurichan} & dgnl & CC-BY~4.0 \\
\addlinespace[1pt]
bicycle\_0 & bicycle & \href{https://sketchfab.com/3d-models/99d6dce2e49e4ba185ac108ab044524d}{Bike Ardis Verona 28"} & oksana\_grym & CC-BY~4.0 \\
bicycle\_1 & bicycle & \href{https://sketchfab.com/3d-models/fe10f12853044affbdc9e835eabc2c81}{BMX Bike} & erdmdgdln & CC-BY~4.0 \\
bicycle\_2 & bicycle & \href{https://sketchfab.com/3d-models/43860f8a9f174cb9b9cc15a3f6786fbf}{3D road bike} & jamielynne69 & CC-BY~4.0 \\
\addlinespace[1pt]
teapot\_0 & teapot & \href{https://sketchfab.com/3d-models/46376f79fe094112b639f06c6661e0cb}{Teapot Old 2 100517} & aus792 & CC-BY~4.0 \\
teapot\_1 & teapot & \href{https://sketchfab.com/3d-models/057932f264fe4f84b070fc3d9104fde8}{Substance Painter} & luiza.sabyr & CC-BY~4.0 \\
teapot\_2$^\dagger$ & teapot & \href{https://sketchfab.com/3d-models/0c55bd8e29384070a72c33ef744d11be}{Kettle} & Mustafa97 & CC-BY~4.0 \\
\addlinespace[1pt]
lamp\_0 & lamp & \href{https://sketchfab.com/3d-models/9c97e41b7e4345ecb3796500e036eae7}{Banker Lamp} & metagrundierung & CC-BY~4.0 \\
lamp\_1 & lamp & \href{https://sketchfab.com/3d-models/c277c4d1742b4f118becbfefd325ce71}{Antique Lamp} & aya.albayati & CC-BY~4.0 \\
lamp\_2 & lamp & \href{https://sketchfab.com/3d-models/75d0449d82464b468a85a94a4cf713a3}{Roanoke Street Lamp} & loganh96 & CC-BY~4.0 \\
\bottomrule
\end{tabular}
\caption{\textbf{PROPOSE objects.} The 36 objects (12 categories $\times$ 3 instances), taken from Objaverse~\cite{deitke2023objaverse}, with their source models on Sketchfab, authors and licenses. All are licensed under CC-BY 4.0; we rescaled and reoriented each model and rendered it in our scenes. $^\dagger$: held-out object, seen only at test time (\texttt{test\_unseen}).}
\label{tab:propose_objects}
\end{table*}

\begin{table}[h]
\centering
\setlength{\tabcolsep}{4pt}
\begin{tabular}{llll}
\toprule
Room & Floor texture & Wall texture & License \\
\midrule
room\_0 & \href{https://polyhaven.com/a/wood_floor}{Wood Floor} & \href{https://polyhaven.com/a/beige_wall_001}{Beige Wall 001} & CC0 \\
room\_1 & \href{https://polyhaven.com/a/floor_tiles_06}{Floor Tiles 06} & \href{https://polyhaven.com/a/red_brick}{Red Brick} & CC0 \\
room\_2 & \href{https://polyhaven.com/a/concrete_floor_worn_001}{Concrete Floor Worn 001} & \href{https://polyhaven.com/a/painted_plaster_wall}{Painted Plaster Wall} & CC0 \\
\bottomrule
\end{tabular}
\caption{\textbf{PROPOSE rooms.} Floor and wall textures of the three rooms, from Poly Haven
(\url{https://polyhaven.com}), released under CC0 (public domain).}
\label{tab:propose_rooms}
\end{table}

\onecolumn

\section{Ablations}\label{apd:second}

\subsection{BFD Ablation: the Layer Factor}

BFD-pos is BFD without the removal of the layer factor $\boldsymbol{\mu}_{\mathrm{L}}$ (Eq.~\eqref{eq:bfd_factors}), from the same fit on COCO. Tab.~\ref{tab:bfd_layer} compares them on every metric and Tab.~\ref{tab:bfd_layer_bench} on each semantic benchmark.

\noindent
\textbf{Position and geometry.}
The two variants remove the same position: patch errors differ by at most $0.4$ (linear) and $0.1$ (MLP) on every backbone. The geometry probes differ by at most $1.5^\circ$ in rotation error and $2.7$ $R^2$ points, on single probe runs.

\noindent
\textbf{Semantics.}
The layer factor changes the semantic scores, in a direction that depends on the backbone. Keeping it raises the mean mIoU on four of the five backbones, most on DINOv3-B ($+1.0\to+2.9$) and SigLIP2-B ($-3.3\to-0.6$), and lowers it on C-RADIOv4 ($+1.6\to-0.5$). BFD's losses are at the object level: on Pascal-O and SPIN-O, DINOv3-B goes from $-7.2$ and $-2.8$ with BFD to $+5.7$ and $+1.5$ with BFD-pos. Conversely, C-RADIOv4's gains on COCO-20$^i$, LVIS-92$^i$, iSAID-5$^i$ and SUIM nearly vanish when $\boldsymbol{\mu}_{\mathrm{L}}$ is kept.

\noindent
We attribute these differences to two properties of the layer factor. First, $\boldsymbol{\mu}_{\mathrm{L}}$ is the mean feature over the calibration set. Beyond the layer-wide offset, it may therefore also absorb statistics specific to that set, which act as calibration confounders. Therefore, removing it might help on benchmarks close to the calibration set but hurt on others. Second, removing it re-centers ther feature at origin, which affects clusters from the in-context segmentation pipeline, as it merges regions above a fixed cosine similarity threshold.

\begin{table*}[h]
\centering
\resizebox{\textwidth}{!}{%
\begin{tabular}{llcccccccccc}
\toprule
 & & \multicolumn{2}{c}{Semantic $\uparrow$} & \multicolumn{2}{c}{Rot.\ err.\ ($^\circ$) $\downarrow$} & \multicolumn{2}{c}{Local $z$ $R^2$ $\uparrow$} & \multicolumn{2}{c}{Depth $R^2$ $\uparrow$} & \multicolumn{2}{c}{Patch err.\ $\uparrow$} \\
\cmidrule(lr){3-4} \cmidrule(lr){5-6} \cmidrule(lr){7-8} \cmidrule(lr){9-10} \cmidrule(lr){11-12}
Model & Method & mIoU & PCK & LP & MLP & LP & MLP & LP & MLP & LP & MLP \\
\midrule
\multicolumn{2}{l}{Random guess} & 12.7 & 2.0 & 126.5 & 126.5 & 0.0 & 0.0 & 0.0 & 0.0 & 24.48 & 24.48 \\
\midrule
\multirow{3}{*}{DINOv3-B} & None & 42.8 & 48.7 & 76.1 & 52.7 & 49.2 & 81.2 & 58.9 & 73.7 & 1.34 & 0.42 \\
 & $\Delta$ BFD & \cellcolor{better2}+1.0 & \cellcolor{better4}+5.1 & \cellcolor{worse2}+0.3 & \cellcolor{better1}$-$0.2 & \cellcolor{worse3}$-$0.7 & \cellcolor{worse2}$-$0.7 & \cellcolor{better2}+1.0 & \cellcolor{better1}+0.5 & \cellcolor{better2}+2.2 & \cellcolor{better1}+0.1 \\
 & $\Delta$ BFD-pos & \cellcolor{better4}+2.9 & \cellcolor{better4}+5.6 & \cellcolor{worse2}+0.5 & \cellcolor{better1}$-$0.2 & \cellcolor{worse2}$-$0.3 & \cellcolor{worse4}$-$1.3 & \cellcolor{better2}+1.3 & \cellcolor{better4}+3.2 & \cellcolor{better2}+2.3 & \cellcolor{better1}+0.1 \\
\midrule
\multirow{3}{*}{DINOv2-B reg} & None & 37.0 & 52.1 & 86.1 & 60.4 & 44.4 & 75.8 & 45.2 & 65.3 & 4.89 & 0.98 \\
 & $\Delta$ BFD & \cellcolor{better2}+1.3 & \cellcolor{better1}+0.9 & \cellcolor{worse3}+0.6 & \cellcolor{better1}$-$0.2 & \cellcolor{worse4}$-$1.0 & \cellcolor{worse4}$-$1.7 & \cellcolor{worse1}$-$0.5 & \cellcolor{worse1}$-$0.2 & \cellcolor{better2}+1.9 & \cellcolor{better1}+0.09 \\
 & $\Delta$ BFD-pos & \cellcolor{better2}+1.6 & \cellcolor{better1}+0.7 & \cellcolor{worse3}+0.5 & \cellcolor{better1}$-$0.3 & \cellcolor{worse4}$-$1.0 & \cellcolor{worse2}$-$0.7 & \cellcolor{worse1}$-$0.5 & 0.0 & \cellcolor{better2}+1.9 & \cellcolor{better1}+0.09 \\
\midrule
\multirow{3}{*}{SigLIP2-B} & None & 28.8 & 29.7 & 97.6 & 85.0 & 29.0 & 60.4 & 42.5 & 66.2 & 10.46 & 1.53 \\
 & $\Delta$ BFD & \cellcolor{worse4}$-$3.3 & \cellcolor{better1}+1.4 & \cellcolor{worse1}+0.3 & \cellcolor{better1}$-$0.2 & 0.0 & \cellcolor{better4}+1.6 & \cellcolor{better1}+0.2 & \cellcolor{worse2}$-$1.0 & \cellcolor{better4}+5.3 & \cellcolor{better4}+1.7 \\
 & $\Delta$ BFD-pos & \cellcolor{worse1}$-$0.6 & \cellcolor{worse1}$-$1.0 & \cellcolor{worse1}+0.2 & \cellcolor{worse4}+1.3 & \cellcolor{worse1}$-$0.2 & \cellcolor{worse2}$-$0.7 & \cellcolor{worse1}$-$0.3 & \cellcolor{better1}+0.4 & \cellcolor{better4}+5.5 & \cellcolor{better4}+1.7 \\
\midrule
\multirow{3}{*}{C-RADIOv4-SO400M} & None & 39.2 & 57.6 & 65.4 & 43.9 & 63.1 & 83.5 & 59.0 & 78.8 & 1.01 & 0.34 \\
 & $\Delta$ BFD & \cellcolor{better2}+1.6 & \cellcolor{better1}+1.3 & \cellcolor{worse1}+0.07 & \cellcolor{better4}$-$1.6 & \cellcolor{better1}+0.2 & \cellcolor{worse1}$-$0.1 & 0.0 & \cellcolor{better4}+2.5 & \cellcolor{better3}+3.1 & \cellcolor{better1}+0.2 \\
 & $\Delta$ BFD-pos & \cellcolor{worse1}$-$0.5 & \cellcolor{worse2}$-$1.4 & \cellcolor{worse2}+0.3 & \cellcolor{better4}$-$1.8 & \cellcolor{better2}+0.3 & \cellcolor{better1}+0.2 & \cellcolor{worse1}$-$0.1 & \cellcolor{better3}+2.2 & \cellcolor{better3}+3.1 & \cellcolor{better1}+0.3 \\
\midrule
\multirow{3}{*}{MAE-B} & None & 14.1 & 6.0 & 115.9 & 104.7 & 9.9 & 32.8 & 27.9 & 48.7 & 3.31 & 0.54 \\
 & $\Delta$ BFD & \cellcolor{worse1}$-$0.5 & \cellcolor{worse1}$-$0.2 & \cellcolor{worse1}+0.01 & \cellcolor{worse4}+1.4 & \cellcolor{worse1}$-$0.2 & \cellcolor{better4}+1.5 & \cellcolor{worse4}$-$2.6 & \cellcolor{worse4}$-$3.0 & \cellcolor{better2}+2.7 & \cellcolor{better2}+0.5 \\
 & $\Delta$ BFD-pos & 0.0 & \cellcolor{worse1}$-$0.3 & \cellcolor{worse1}+0.08 & \cellcolor{worse2}+0.8 & \cellcolor{worse1}$-$0.2 & \cellcolor{better3}+1.2 & \cellcolor{worse4}$-$2.0 & \cellcolor{worse1}$-$0.6 & \cellcolor{better2}+2.3 & \cellcolor{better2}+0.5 \\
\bottomrule
\end{tabular}
}
\caption{BFD ablation with vs.\ without the layer factor across three modes (Content, Layer, and Position). $\Delta$BFD-pos removes only the position factor while keeping the layer factor; $\Delta$BFD removes both. Removing the layer factor mostly hurts performance. Blue denotes desirable changes; red denotes the opposite.}
\label{tab:bfd_layer}
\end{table*}

\begin{table*}[t]
\centering
\resizebox{\textwidth}{!}{%
\begin{tabular}{llcccccccccc}
\toprule
 & & \multicolumn{9}{c}{Segmentation mIoU $\uparrow$} & \multicolumn{1}{c}{Keypoints $\uparrow$} \\
\cmidrule(lr){3-11} \cmidrule(lr){12-12}
Model & Method & COCO-20$^i$ & LVIS-92$^i$ & Pascal-O & SPIN-O & Pascal-P & SPIN-P & iSAID-5$^i$ & ISIC & SUIM & SPair-71k \\
\midrule
\multicolumn{2}{l}{Random guess} & 10.0 & 4.8 & 18.8 & 20.0 & 3.2 & 6.2 & 15.5 & 18.2 & 17.6 & 2.0 \\
\midrule
\multirow{3}{*}{DINOv3-B} & None & 46.7 & 24.8 & 62.9 & 82.9 & 17.8 & 35.2 & 31.9 & 40.3 & 43.1 & 48.7 \\
 & $\Delta$ BFD & \cellcolor{better2}+2.1 & \cellcolor{better4}+5.0 & \cellcolor{worse4}$-$7.2 & \cellcolor{worse2}$-$2.8 & \cellcolor{better3}+1.3 & \cellcolor{better2}+0.8 & \cellcolor{better3}+3.9 & \cellcolor{better1}+0.4 & \cellcolor{better4}+5.9 & \cellcolor{better4}+5.1 \\
 & $\Delta$ BFD-pos & \cellcolor{better4}+4.0 & \cellcolor{better2}+3.0 & \cellcolor{better3}+5.7 & \cellcolor{better1}+1.5 & \cellcolor{better4}+2.0 & \cellcolor{better3}+1.6 & \cellcolor{better3}+3.2 & \cellcolor{better1}+0.4 & \cellcolor{better4}+5.2 & \cellcolor{better4}+5.6 \\
\midrule
\multirow{3}{*}{DINOv2-B reg} & None & 38.2 & 28.9 & 31.5 & 55.3 & 25.3 & 33.5 & 32.6 & 48.9 & 38.9 & 52.1 \\
 & $\Delta$ BFD & \cellcolor{better1}+1.3 & \cellcolor{better2}+1.9 & \cellcolor{better1}+0.5 & \cellcolor{better1}+1.0 & \cellcolor{better1}+0.5 & \cellcolor{better2}+0.8 & \cellcolor{better2}+2.7 & \cellcolor{better1}+0.6 & \cellcolor{better2}+2.4 & \cellcolor{better1}+0.9 \\
 & $\Delta$ BFD-pos & \cellcolor{better2}+2.4 & \cellcolor{better2}+2.2 & \cellcolor{better1}+1.4 & \cellcolor{better1}+0.9 & \cellcolor{better1}+0.4 & 0.0 & \cellcolor{better2}+2.8 & \cellcolor{better2}+1.5 & \cellcolor{better2}+2.4 & \cellcolor{better1}+0.7 \\
\midrule
\multirow{3}{*}{SigLIP2-B} & None & 29.5 & 19.4 & 39.9 & 50.8 & 12.7 & 17.0 & 26.0 & 32.8 & 31.2 & 29.7 \\
 & $\Delta$ BFD & \cellcolor{worse3}$-$3.2 & \cellcolor{better1}+0.2 & \cellcolor{worse4}$-$8.3 & \cellcolor{worse4}$-$6.0 & \cellcolor{worse2}$-$0.7 & \cellcolor{worse4}$-$1.9 & \cellcolor{worse4}$-$5.7 & \cellcolor{worse4}$-$3.1 & \cellcolor{worse1}$-$1.3 & \cellcolor{better1}+1.4 \\
 & $\Delta$ BFD-pos & \cellcolor{worse1}$-$0.6 & \cellcolor{worse1}$-$0.1 & \cellcolor{worse1}$-$2.0 & \cellcolor{worse1}$-$1.2 & \cellcolor{better2}+0.6 & \cellcolor{worse2}$-$0.9 & \cellcolor{worse1}$-$0.5 & \cellcolor{worse1}$-$0.2 & \cellcolor{worse1}$-$0.4 & \cellcolor{worse1}$-$1.0 \\
\midrule
\multirow{3}{*}{C-RADIOv4-SO400M} & None & 48.6 & 30.0 & 65.3 & 78.1 & 18.6 & 29.2 & 25.6 & 22.7 & 34.4 & 57.6 \\
 & $\Delta$ BFD & \cellcolor{better4}+5.2 & \cellcolor{better4}+6.6 & \cellcolor{worse2}$-$2.7 & \cellcolor{worse1}$-$0.6 & \cellcolor{better3}+1.2 & 0.0 & \cellcolor{better2}+2.0 & 0.0 & \cellcolor{better2}+2.4 & \cellcolor{better1}+1.3 \\
 & $\Delta$ BFD-pos & \cellcolor{better1}+1.1 & \cellcolor{better1}+1.2 & \cellcolor{worse2}$-$2.2 & \cellcolor{worse1}$-$1.4 & \cellcolor{worse1}$-$0.3 & \cellcolor{worse4}$-$2.2 & \cellcolor{better1}+0.1 & \cellcolor{worse1}$-$0.1 & \cellcolor{worse1}$-$0.2 & \cellcolor{worse2}$-$1.4 \\
\midrule
\multirow{3}{*}{MAE-B} & None & 10.5 & 5.5 & 18.5 & 22.3 & 3.3 & 6.3 & 20.6 & 20.4 & 19.7 & 6.0 \\
 & $\Delta$ BFD & \cellcolor{worse1}$-$0.4 & \cellcolor{worse1}$-$0.1 & \cellcolor{worse1}$-$0.8 & \cellcolor{worse1}$-$0.9 & \cellcolor{better1}+0.3 & \cellcolor{worse1}$-$0.1 & 0.0 & \cellcolor{worse2}$-$1.2 & \cellcolor{worse2}$-$1.7 & \cellcolor{worse1}$-$0.2 \\
 & $\Delta$ BFD-pos & \cellcolor{worse1}$-$0.2 & 0.0 & \cellcolor{worse1}$-$0.2 & \cellcolor{worse1}$-$0.2 & \cellcolor{worse1}$-$0.5 & \cellcolor{worse1}$-$0.1 & \cellcolor{better1}+0.6 & \cellcolor{better1}+0.3 & \cellcolor{better1}+0.3 & \cellcolor{worse1}$-$0.3 \\
\bottomrule
\end{tabular}
}
\caption{BFD ablation with and without layer factor, per semantic benchmark. Rows and colors as in Tab.~\ref{tab:bfd_layer}.}
\label{tab:bfd_layer_bench}
\end{table*}

\subsection{INSID3 and RASA Ablations: removing the same dimensions}
INSID3 and RASA both project out a linear subspace, but of very different size at their default settings: $k=10\%$ of the dimensions ($77$ of $768$) against nine planes ($18$). Tab.~\ref{tab:insid3_rasa_ablation} and Tab.~\ref{tab:insid3_rasa_ablation_dinov2_reg_base} ablate the size of the removal, on DINOv3-B and DINOv2-B reg: we grow INSID3's $k$, and we compare the two methods at the same number of removed dimensions $d$.

\noindent
\textbf{Growing $k$.}
INSID3's semantic gain is already there with the fewest dimensions. On DINOv3-B, $k=1\%$ gives $+3.1$ mIoU and $+5.9$ PCK, the peak is $+3.4$ mIoU at $k=10\%$, and larger subspaces lose part of it ($+2.5$ at $k=75\%$, with PCK at $-2.5$). On DINOv2-B reg the mIoU keeps rising with $k$, from $+1.4$ to $+3.1$, while PCK falls from $+0.4$ to $-3.3$. On both backbones geometrical tasks loose performance as $k$ increases: at $k=75\%$ the linear rotation error rises by $15^\circ$ and $12^\circ$ and the MLP depth $R^2$ drops by $21$ points. Position is barely removed at any $k$: the linear patch error rises by at most $0.6$ patches and the MLP's by at most $1.5$, against $24.48$ for the random guess.

\noindent
\textbf{Same number of dimensions.}
By matching the number of dimensions $d$ to remove we can measure to what extend both methods are removing the same information, and both act differently. With only two dimensions INSID3 gains $+2.6$ mIoU and $+5.1$ PCK on DINOv3-B, where RASA's first plane gains $+0.2$ and $+0.2$; at $d=18$ the gains are $+3.2$ and $+5.9$ against $+0.9$ and $+1.0$. On DINOv2-B reg the gap is smaller, $+1.0$ to $+1.5$ mIoU for INSID3 against $+0.02$ to $+0.6$ for RASA, and RASA's PCK gain is the larger one at $d=18$ ($+0.9$ against $+0.3$). RASA's gain grows with each added plane, while INSID3's is almost flat from $d=6$ on. RASA leaves the position probes unchanged: its patch errors move by at most $0.02$ patches on both backbones, and its linear geometry probes by at most $0.1$. Its MLP geometry columns move by up to $1.8^\circ$ and $3.1$ $R^2$ points without a trend across planes.

\begin{table*}[t]
\centering
\resizebox{\linewidth}{!}{%
\begin{tabular}{llccccccccccc}
\toprule
 & & \multicolumn{1}{c}{Removed} & \multicolumn{2}{c}{Semantic $\uparrow$} & \multicolumn{2}{c}{Rot.\ err.\ ($^\circ$) $\downarrow$} & \multicolumn{2}{c}{Local $z$ $R^2$ $\uparrow$} & \multicolumn{2}{c}{Depth $R^2$ $\uparrow$} & \multicolumn{2}{c}{Patch err.\ $\uparrow$} \\
\cmidrule(lr){3-3} \cmidrule(lr){4-5} \cmidrule(lr){6-7} \cmidrule(lr){8-9} \cmidrule(lr){10-11} \cmidrule(lr){12-13}
Ablation & Method & dims & mIoU & PCK & LP & MLP & LP & MLP & LP & MLP & LP & MLP \\
\midrule
\multicolumn{1}{l}{Random guess} & & & 12.7 & 2.0 & 126.5 & 126.5 & 0.0 & 0.0 & 0.0 & 0.0 & 24.48 & 24.48 \\
\midrule
\multicolumn{2}{l}{DINOv3-B, no debiasing} & 0 & 42.8 & 48.7 & 76.1 & 52.7 & 49.2 & 81.2 & 58.9 & 73.7 & 1.34 & 0.42 \\
\midrule
\multirow{6}{*}{Growing $k$} & $\Delta$ INSID3, $k=1\%$ & 8 & \cellcolor{better4}+3.1 & \cellcolor{better4}+5.9 & \cellcolor{worse1}+0.1 & \cellcolor{worse1}+0.04 & \cellcolor{better1}+0.2 & 0.0 & 0.0 & \cellcolor{better1}+1.4 & \cellcolor{better4}+0.6 & \cellcolor{better1}+0.2 \\
 & $\Delta$ INSID3, $k=5\%$ & 38 & \cellcolor{better4}+3.3 & \cellcolor{better4}+5.7 & \cellcolor{worse1}+0.8 & \cellcolor{worse1}+0.1 & \cellcolor{worse1}$-$0.2 & 0.0 & \cellcolor{worse1}$-$1.4 & \cellcolor{worse1}$-$1.0 & \cellcolor{better3}+0.5 & \cellcolor{better1}+0.2 \\
 & $\Delta$ INSID3, $k=10\%$ & 77 & \cellcolor{better4}+3.4 & \cellcolor{better4}+5.7 & \cellcolor{worse1}+2.2 & \cellcolor{worse1}+0.9 & \cellcolor{worse2}$-$1.0 & \cellcolor{better1}+1.4 & \cellcolor{worse1}$-$0.7 & \cellcolor{worse1}$-$2.5 & \cellcolor{better3}+0.4 & \cellcolor{better1}+0.3 \\
 & $\Delta$ INSID3, $k=25\%$ & 192 & \cellcolor{better4}+3.0 & \cellcolor{better3}+4.5 & \cellcolor{worse1}+3.3 & \cellcolor{worse1}+1.0 & \cellcolor{worse3}$-$2.4 & \cellcolor{worse1}$-$1.2 & \cellcolor{worse2}$-$2.4 & \cellcolor{worse1}$-$0.9 & \cellcolor{better3}+0.3 & \cellcolor{better2}+0.4 \\
 & $\Delta$ INSID3, $k=50\%$ & 384 & \cellcolor{better4}+2.6 & \cellcolor{better2}+1.8 & \cellcolor{worse3}+8.0 & \cellcolor{worse2}+2.3 & \cellcolor{worse4}$-$4.0 & \cellcolor{worse3}$-$3.3 & \cellcolor{worse4}$-$7.8 & \cellcolor{worse3}$-$13 & \cellcolor{better3}+0.4 & \cellcolor{better3}+0.6 \\
 & $\Delta$ INSID3, $k=75\%$ & 576 & \cellcolor{better3}+2.5 & \cellcolor{worse2}$-$2.5 & \cellcolor{worse4}+15 & \cellcolor{worse4}+7.9 & \cellcolor{worse4}$-$3.9 & \cellcolor{worse4}$-$6.3 & \cellcolor{worse4}$-$6.1 & \cellcolor{worse4}$-$21 & \cellcolor{better3}+0.4 & \cellcolor{better4}+1.1 \\
\midrule
\multirow{10}{*}{Same $d$} & $\Delta$ INSID3 & 2 & \cellcolor{better4}+2.6 & \cellcolor{better4}+5.1 & \cellcolor{better1}$-$0.04 & \cellcolor{better1}$-$0.2 & \cellcolor{better1}+0.1 & \cellcolor{worse1}$-$1.1 & \cellcolor{better1}+0.1 & \cellcolor{better1}+0.3 & \cellcolor{better4}+0.7 & \cellcolor{better1}+0.06 \\
 & $\Delta$ RASA, 1 plane & 2 & \cellcolor{better1}+0.2 & \cellcolor{better1}+0.2 & \cellcolor{worse1}+0.1 & \cellcolor{worse1}+1.3 & 0.0 & \cellcolor{worse1}$-$1.1 & 0.0 & \cellcolor{better1}+2.1 & 0.0 & 0.0 \\
\addlinespace[3pt]
 & $\Delta$ INSID3 & 6 & \cellcolor{better4}+3.1 & \cellcolor{better4}+5.9 & \cellcolor{worse1}+0.1 & \cellcolor{better1}$-$0.07 & \cellcolor{better1}+0.2 & \cellcolor{worse1}$-$1.0 & 0.0 & \cellcolor{better1}+0.8 & \cellcolor{better4}+0.6 & \cellcolor{better1}+0.2 \\
 & $\Delta$ RASA, 3 planes & 6 & \cellcolor{better1}+0.4 & \cellcolor{better1}+0.5 & \cellcolor{worse1}+0.09 & \cellcolor{worse1}+0.3 & 0.0 & \cellcolor{worse1}$-$0.8 & 0.0 & \cellcolor{better1}+2.8 & 0.0 & 0.0 \\
\addlinespace[3pt]
 & $\Delta$ INSID3 & 10 & \cellcolor{better4}+3.1 & \cellcolor{better4}+5.8 & \cellcolor{worse1}+0.1 & \cellcolor{worse1}+0.8 & \cellcolor{better1}+0.3 & \cellcolor{worse1}$-$0.2 & \cellcolor{worse1}$-$0.1 & \cellcolor{better1}+0.8 & \cellcolor{better4}+0.5 & \cellcolor{better1}+0.2 \\
 & $\Delta$ RASA, 5 planes & 10 & \cellcolor{better1}+0.6 & \cellcolor{better1}+0.7 & \cellcolor{worse1}+0.09 & \cellcolor{worse1}+1.7 & 0.0 & \cellcolor{better1}+0.6 & 0.0 & \cellcolor{worse1}$-$3.1 & 0.0 & 0.0 \\
\addlinespace[3pt]
 & $\Delta$ INSID3 & 14 & \cellcolor{better4}+3.1 & \cellcolor{better4}+6.0 & \cellcolor{worse1}+0.3 & \cellcolor{worse1}+0.3 & \cellcolor{better1}+0.1 & \cellcolor{worse1}$-$1.2 & \cellcolor{worse1}$-$0.3 & \cellcolor{better1}+0.7 & \cellcolor{better4}+0.5 & \cellcolor{better1}+0.2 \\
 & $\Delta$ RASA, 7 planes & 14 & \cellcolor{better1}+0.7 & \cellcolor{better1}+0.8 & \cellcolor{worse1}+0.09 & \cellcolor{worse1}+1.8 & 0.0 & \cellcolor{worse1}$-$0.1 & 0.0 & \cellcolor{worse1}$-$0.5 & 0.0 & \cellcolor{better1}+0.01 \\
\addlinespace[3pt]
 & $\Delta$ INSID3 & 18 & \cellcolor{better4}+3.2 & \cellcolor{better4}+5.9 & \cellcolor{worse1}+0.3 & \cellcolor{worse1}+0.8 & 0.0 & \cellcolor{worse1}$-$0.5 & \cellcolor{worse1}$-$0.3 & \cellcolor{better1}+2.2 & \cellcolor{better4}+0.5 & \cellcolor{better1}+0.2 \\
 & $\Delta$ RASA, 9 planes & 18 & \cellcolor{better2}+0.9 & \cellcolor{better1}+1.0 & \cellcolor{worse1}+0.09 & \cellcolor{better1}$-$0.8 & 0.0 & \cellcolor{worse1}$-$0.8 & \cellcolor{better1}+0.1 & \cellcolor{better1}+0.1 & 0.0 & 0.0 \\
\bottomrule
\end{tabular}}
\caption{INSID3 and RASA ablations on DINOv3-B. The first row is random guess, the second without debiasing and the others are changes against it ($\Delta$); dims is the number of directions each setting removes, out of $D=768$. Growing $k$: INSID3 removing the top $k\%$ of the singular directions of the content-free image. Same $d$: INSID3 and RASA removing the same number of directions, the top $d$ singular directions against RASA's first $d/2$ planes (all nine at 18). Cell color is the change against no debiasing, blue indicates better direction and red the worse. }
\label{tab:insid3_rasa_ablation}
\end{table*}

\begin{table*}[t]
\centering
\resizebox{\linewidth}{!}{%
\begin{tabular}{llccccccccccc}
\toprule
 & & \multicolumn{1}{c}{Removed} & \multicolumn{2}{c}{Semantic $\uparrow$} & \multicolumn{2}{c}{Rot.\ err.\ ($^\circ$) $\downarrow$} & \multicolumn{2}{c}{Local $z$ $R^2$ $\uparrow$} & \multicolumn{2}{c}{Depth $R^2$ $\uparrow$} & \multicolumn{2}{c}{Patch err.\ $\uparrow$} \\
\cmidrule(lr){3-3} \cmidrule(lr){4-5} \cmidrule(lr){6-7} \cmidrule(lr){8-9} \cmidrule(lr){10-11} \cmidrule(lr){12-13}
Ablation & Method & dims & mIoU & PCK & LP & MLP & LP & MLP & LP & MLP & LP & MLP \\
\midrule
\multicolumn{1}{l}{Random guess} & & & 12.7 & 2.0 & 126.5 & 126.5 & 0.0 & 0.0 & 0.0 & 0.0 & 24.48 & 24.48 \\
\midrule
\multicolumn{2}{l}{DINOv2-B reg, no debiasing} & 0 & 37.0 & 52.1 & 86.1 & 60.4 & 44.4 & 75.8 & 45.2 & 65.3 & 4.89 & 0.98 \\
\midrule
\multirow{6}{*}{Growing $k$} & $\Delta$ INSID3, $k=1\%$ & 8 & \cellcolor{better2}+1.4 & \cellcolor{better1}+0.4 & \cellcolor{worse1}+0.6 & \cellcolor{worse1}+0.6 & \cellcolor{worse1}$-$0.1 & \cellcolor{worse1}$-$0.8 & \cellcolor{better1}+0.5 & \cellcolor{worse1}$-$0.8 & \cellcolor{better3}+0.3 & \cellcolor{better1}+0.09 \\
 & $\Delta$ INSID3, $k=5\%$ & 38 & \cellcolor{better2}+1.5 & \cellcolor{better1}+0.09 & \cellcolor{worse1}+1.0 & \cellcolor{better1}$-$0.6 & \cellcolor{worse1}$-$0.4 & \cellcolor{better1}+0.5 & \cellcolor{worse2}$-$0.9 & \cellcolor{worse1}$-$2.4 & \cellcolor{better3}+0.3 & \cellcolor{better1}+0.2 \\
 & $\Delta$ INSID3, $k=10\%$ & 77 & \cellcolor{better3}+1.5 & \cellcolor{worse1}$-$0.05 & \cellcolor{worse1}+1.1 & \cellcolor{better1}$-$0.5 & \cellcolor{worse2}$-$0.7 & \cellcolor{worse1}$-$0.8 & \cellcolor{worse2}$-$1.3 & \cellcolor{worse1}$-$0.6 & \cellcolor{better4}+0.4 & \cellcolor{better1}+0.3 \\
 & $\Delta$ INSID3, $k=25\%$ & 192 & \cellcolor{better3}+1.8 & \cellcolor{worse1}$-$0.6 & \cellcolor{worse1}+2.0 & \cellcolor{worse1}+0.3 & \cellcolor{worse2}$-$1.1 & \cellcolor{worse1}$-$2.1 & \cellcolor{worse3}$-$2.2 & \cellcolor{worse1}$-$1.8 & \cellcolor{better4}+0.4 & \cellcolor{better2}+0.4 \\
 & $\Delta$ INSID3, $k=50\%$ & 384 & \cellcolor{better3}+2.2 & \cellcolor{worse3}$-$1.8 & \cellcolor{worse3}+6.4 & \cellcolor{worse2}+3.3 & \cellcolor{worse4}$-$2.6 & \cellcolor{worse2}$-$3.6 & \cellcolor{worse4}$-$3.2 & \cellcolor{worse2}$-$7.5 & \cellcolor{better4}+0.5 & \cellcolor{better3}+0.8 \\
 & $\Delta$ INSID3, $k=75\%$ & 576 & \cellcolor{better4}+3.1 & \cellcolor{worse4}$-$3.3 & \cellcolor{worse4}+12 & \cellcolor{worse4}+10 & \cellcolor{worse1}$-$0.4 & \cellcolor{worse4}$-$8.8 & \cellcolor{worse1}$-$0.3 & \cellcolor{worse4}$-$21 & \cellcolor{better4}+0.5 & \cellcolor{better4}+1.5 \\
\midrule
\multirow{10}{*}{Same $d$} & $\Delta$ INSID3 & 2 & \cellcolor{better2}+1.0 & \cellcolor{better1}+0.7 & \cellcolor{worse1}+0.2 & \cellcolor{worse1}+0.4 & 0.0 & \cellcolor{worse1}$-$0.1 & \cellcolor{worse1}$-$0.1 & \cellcolor{worse1}$-$1.1 & \cellcolor{better1}+0.1 & \cellcolor{better1}+0.01 \\
 & $\Delta$ RASA, 1 plane & 2 & \cellcolor{better1}+0.02 & \cellcolor{better1}+0.05 & \cellcolor{worse1}+0.07 & \cellcolor{worse1}+0.4 & 0.0 & \cellcolor{worse1}$-$0.4 & \cellcolor{better1}+0.1 & \cellcolor{better1}+1.4 & 0.0 & \cellcolor{better1}+0.01 \\
\addlinespace[3pt]
 & $\Delta$ INSID3 & 6 & \cellcolor{better2}+1.3 & \cellcolor{better1}+0.4 & \cellcolor{worse1}+0.6 & \cellcolor{better1}$-$0.7 & \cellcolor{better1}+0.1 & \cellcolor{worse1}$-$1.6 & \cellcolor{better1}+0.2 & \cellcolor{better1}+0.7 & \cellcolor{better3}+0.3 & \cellcolor{better1}+0.08 \\
 & $\Delta$ RASA, 3 planes & 6 & \cellcolor{better1}+0.3 & \cellcolor{better1}+0.3 & \cellcolor{worse1}+0.06 & \cellcolor{worse1}+0.05 & 0.0 & \cellcolor{better1}+0.2 & \cellcolor{better1}+0.1 & \cellcolor{better1}+0.8 & \cellcolor{better1}+0.01 & \cellcolor{better1}+0.01 \\
\addlinespace[3pt]
 & $\Delta$ INSID3 & 10 & \cellcolor{better2}+1.4 & \cellcolor{better1}+0.3 & \cellcolor{worse1}+0.6 & \cellcolor{better1}$-$0.9 & \cellcolor{worse1}$-$0.3 & \cellcolor{worse1}$-$0.7 & \cellcolor{better1}+0.3 & \cellcolor{worse1}$-$1.4 & \cellcolor{better3}+0.3 & \cellcolor{better1}+0.09 \\
 & $\Delta$ RASA, 5 planes & 10 & \cellcolor{better1}+0.4 & \cellcolor{better1}+0.6 & \cellcolor{worse1}+0.07 & \cellcolor{worse1}+0.3 & 0.0 & \cellcolor{worse1}$-$0.6 & \cellcolor{better1}+0.1 & \cellcolor{better1}+2.2 & \cellcolor{better1}+0.01 & 0.0 \\
\addlinespace[3pt]
 & $\Delta$ INSID3 & 14 & \cellcolor{better2}+1.4 & \cellcolor{better1}+0.3 & \cellcolor{worse1}+0.7 & \cellcolor{better1}$-$0.8 & \cellcolor{worse1}$-$0.4 & \cellcolor{worse1}$-$1.9 & \cellcolor{better1}+0.5 & \cellcolor{worse1}$-$0.6 & \cellcolor{better3}+0.3 & \cellcolor{better1}+0.1 \\
 & $\Delta$ RASA, 7 planes & 14 & \cellcolor{better1}+0.6 & \cellcolor{better1}+0.7 & \cellcolor{worse1}+0.07 & \cellcolor{worse1}+0.1 & 0.0 & \cellcolor{worse1}$-$0.3 & \cellcolor{better1}+0.1 & \cellcolor{worse1}$-$0.9 & \cellcolor{better1}+0.02 & \cellcolor{better1}+0.01 \\
\addlinespace[3pt]
 & $\Delta$ INSID3 & 18 & \cellcolor{better2}+1.5 & \cellcolor{better1}+0.3 & \cellcolor{worse1}+0.8 & \cellcolor{better1}$-$0.6 & \cellcolor{worse1}$-$0.4 & \cellcolor{worse1}$-$0.1 & 0.0 & \cellcolor{worse1}$-$1.0 & \cellcolor{better3}+0.3 & \cellcolor{better1}+0.1 \\
 & $\Delta$ RASA, 9 planes & 18 & \cellcolor{better1}+0.6 & \cellcolor{better2}+0.9 & \cellcolor{worse1}+0.07 & \cellcolor{worse1}+0.1 & 0.0 & \cellcolor{better1}+0.1 & \cellcolor{better1}+0.1 & \cellcolor{worse1}$-$0.6 & \cellcolor{better1}+0.02 & \cellcolor{better1}+0.01 \\
\bottomrule
\end{tabular}}
\caption{INSID3 and RASA ablations on DINOv2-B reg. Rows, method settings and evaluation benchmarks as in Tab.~\ref{tab:insid3_rasa_ablation}.}
\label{tab:insid3_rasa_ablation_dinov2_reg_base}
\end{table*}

\subsection{Input resolution Ablation}

\paragraph{Input resolution.}
Table~\ref{tab:resolution_dinov3} varies the input resolution of DINOv3-B, square inputs of 256, 512 and 1024\,px, and a native setting in which each image keeps its own size and aspect ratio. No debiaser is refitted as BFD uses its 1024\,px fit with the per-position mean resized to the feature grid, and INSID3 computes its blank image at the input resolution. Scores without debiasing rise with resolution, and so does the benefit of debiasing as at 256\,px both methods have little effect, while at 512 and 1024\,px they give gains similar to those in the main paper. The native setting behaves like the higher resolutions on most benchmarks. Two exceptions follow from the image sizes: Pascal-Part, whose native images are small, and iSAID-5$^i$, whose 256\,px tiles make native identical to 256\,px. On PROPOSE, the linear probe shows BFD removing position at every resolution except 256\,px while leaving rotation and depth unchanged, which suggests that at 256\,px, the resized 1024\,px fit may not transfer well. With the MLP probe, position remains almost fully recoverable at every resolution and after either method, while rotation and depth are better read throughout and change little with debiasing. This suggests that both methods are most effective at removing the linear component of position, while higher-order positional effects persist and remain accessible to a non-linear readout.

\begin{table*}[t]
\centering
{\footnotesize
\setlength{\tabcolsep}{4pt}
\begin{tabular}{llcccccccccc}
\toprule
 & & \multicolumn{2}{c}{Semantic $\uparrow$} & \multicolumn{2}{c}{Rot.\ err.\ ($^\circ$) $\downarrow$} & \multicolumn{2}{c}{Local $z$ $R^2$ $\uparrow$} & \multicolumn{2}{c}{Depth $R^2$ $\uparrow$} & \multicolumn{2}{c}{Patch err.\ $\uparrow$} \\
\cmidrule(lr){3-4} \cmidrule(lr){5-6} \cmidrule(lr){7-8} \cmidrule(lr){9-10} \cmidrule(lr){11-12}
Input & Method & mIoU & PCK & LP & MLP & LP & MLP & LP & MLP & LP & MLP \\
\midrule
\multirow{3}{*}{256\,px} & None & 32.4 & 31.5 & 91.7 & 74.5 & 42.6 & 72.6 & 55.8 & 70.9 & 3.25 & 0.94 \\
 & $\Delta$ BFD & \cellcolor{worse2}$-$0.8 & \cellcolor{worse1}$-$0.8 & \cellcolor{worse1}+0.2 & \cellcolor{better1}$-$0.3 & \cellcolor{worse1}$-$0.1 & \cellcolor{better2}+0.5 & \cellcolor{better2}+0.3 & 0.0 & \cellcolor{better1}+0.38 & \cellcolor{worse1}$-$0.06 \\
 & $\Delta$ INSID3 & 0.0 & \cellcolor{better1}+0.2 & \cellcolor{worse2}+0.8 & \cellcolor{better2}$-$0.6 & \cellcolor{worse1}$-$0.1 & \cellcolor{better3}+1.0 & \cellcolor{worse2}$-$0.3 & \cellcolor{better1}+0.5 & \cellcolor{better3}+2.25 & \cellcolor{better4}+0.44 \\
\midrule
\multirow{3}{*}{512\,px} & None & 39.9 & 42.8 & 79.9 & 58.2 & 48.3 & 78.1 & 57.9 & 72.5 & 2.34 & 0.66 \\
 & $\Delta$ BFD & \cellcolor{better1}+0.4 & \cellcolor{better3}+4.1 & \cellcolor{worse1}+0.5 & \cellcolor{better1}$-$0.1 & \cellcolor{worse3}$-$0.6 & \cellcolor{better3}+0.9 & \cellcolor{better3}+0.7 & \cellcolor{better2}+0.7 & \cellcolor{better4}+4.09 & \cellcolor{better3}+0.25 \\
 & $\Delta$ INSID3 & \cellcolor{better3}+2.2 & \cellcolor{better3}+3.9 & \cellcolor{worse2}+1.1 & \cellcolor{worse2}+0.8 & \cellcolor{worse4}$-$1.1 & \cellcolor{worse3}$-$0.8 & \cellcolor{worse4}$-$0.8 & \cellcolor{better4}+1.9 & \cellcolor{better1}+0.47 & \cellcolor{better4}+0.47 \\
\midrule
\multirow{3}{*}{1024\,px} & None & 40.0 & 48.7 & 76.1 & 52.7 & 49.2 & 81.2 & 58.9 & 73.7 & 2.09 & 0.66 \\
 & $\Delta$ BFD & \cellcolor{better2}+1.4 & \cellcolor{better4}+5.1 & \cellcolor{worse1}+0.4 & \cellcolor{better1}$-$0.2 & \cellcolor{worse3}$-$0.7 & \cellcolor{worse2}$-$0.7 & \cellcolor{better4}+1.0 & \cellcolor{better1}+0.5 & \cellcolor{better4}+3.47 & \cellcolor{better2}+0.23 \\
 & $\Delta$ INSID3 & \cellcolor{better4}+3.1 & \cellcolor{better4}+5.7 & \cellcolor{worse4}+2.2 & \cellcolor{worse2}+0.9 & \cellcolor{worse4}$-$1.0 & \cellcolor{better4}+1.4 & \cellcolor{worse3}$-$0.7 & \cellcolor{worse4}$-$2.5 & \cellcolor{better1}+0.67 & \cellcolor{better4}+0.42 \\
\midrule
\multirow{3}{*}{Native} & None & 37.0 & 40.1 & 80.6 & 57.3 & 46.3 & 77.8 & 55.4 & 76.2 & 2.06 & 0.71 \\
 & $\Delta$ BFD & \cellcolor{better1}+0.3 & \cellcolor{better3}+3.0 & 0.0 & \cellcolor{better1}$-$0.1 & \cellcolor{worse3}$-$0.6 & \cellcolor{better3}+0.8 & \cellcolor{better3}+0.7 & \cellcolor{better1}+0.5 & \cellcolor{better4}+3.09 & \cellcolor{better2}+0.20 \\
 & $\Delta$ INSID3 & \cellcolor{better3}+1.6 & \cellcolor{better3}+3.1 & \cellcolor{worse3}+1.4 & \cellcolor{better4}$-$1.8 & \cellcolor{worse1}$-$0.1 & \cellcolor{worse2}$-$0.4 & \cellcolor{worse1}$-$0.1 & \cellcolor{worse2}$-$0.8 & \cellcolor{better1}+0.91 & \cellcolor{better3}+0.35 \\
\bottomrule
\end{tabular}}
\caption{DINOv3-B at different input resolutions. Per resolution, the score without debiasing, then each method's change ($\Delta$): BFD fitted on COCO at 1024\,px, its per-position mean resized to the feature grid (no refit), and INSID3 at $k=10\%$, its blank image at the input resolution. Native: each image at its own size and aspect ratio, rounded to 16\,px, long side at most 2048\,px. Cell color is the change against no debiasing, blue indicates better direction
and red worse.}
\label{tab:resolution_dinov3}
\end{table*}

\section{Additional Results}

\subsection{Model size variation}

\paragraph{Model size.}
Here we show how these effects change with model size. Table~\ref{tab:size_dinov3} evaluates DINOv3 at sizes S, B and L on every semantic benchmark and on the PROPOSE probes, again listing the score without debiasing and the change brought by BFD and INSID3. Scores without debiasing improve with size on every semantic benchmark; on PROPOSE, rotation error also decreases with size for both probes. The gains from debiasing, however, remain at every size and are largest for B and L, so the positional bias does not disappear as the backbone grows. The pattern across methods is also stable: BFD improves COCO-20$^i$, LVIS-92$^i$, iSAID-5$^i$, SUIM and SPair-71k at nearly every size, but lowers Pascal-Part and SPIN (here the mean over its four hierarchy levels) at every size, while INSID3 improves nearly every semantic benchmark. On PROPOSE, the linear probe shows BFD removing a similar amount of position at every size with little effect on rotation or depth, whereas INSID3 removes less position at a larger cost in geometry. With the MLP probe, position remains almost fully recoverable at every size and after either method, as in the resolution study, while depth $R^2$ stays mostly constant across sizes.

\begin{table*}[t]
\centering
{\footnotesize
\setlength{\tabcolsep}{4pt}
\begin{tabular}{lrlcccccccccc}
\toprule
 & & & \multicolumn{2}{c}{Semantic $\uparrow$} & \multicolumn{2}{c}{Rot.\ err.\ ($^\circ$) $\downarrow$} & \multicolumn{2}{c}{Local $z$ $R^2$ $\uparrow$} & \multicolumn{2}{c}{Depth $R^2$ $\uparrow$} & \multicolumn{2}{c}{Patch err.\ $\uparrow$} \\
\cmidrule(lr){4-5} \cmidrule(lr){6-7} \cmidrule(lr){8-9} \cmidrule(lr){10-11} \cmidrule(lr){12-13}
Size & Params & Method & mIoU & PCK & LP & MLP & LP & MLP & LP & MLP & LP & MLP \\
\midrule
\multirow{3}{*}{S} & \multirow{3}{*}{22M} & None & 34.8 & 45.5 & 95.9 & 63.0 & 31.8 & 73.2 & 55.3 & 71.5 & 2.77 & 0.63 \\
 & & $\Delta$ BFD & \cellcolor{better1}+0.1 & \cellcolor{better1}+1.4 & \cellcolor{worse1}+0.2 & \cellcolor{worse2}+0.5 & \cellcolor{worse4}$-$0.9 & \cellcolor{worse4}$-$1.6 & \cellcolor{better1}+0.4 & \cellcolor{worse4}$-$5.5 & \cellcolor{better4}+3.4 & \cellcolor{better2}+0.3 \\
 & & $\Delta$ INSID3 & \cellcolor{better2}+1.0 & \cellcolor{better1}+0.4 & \cellcolor{worse2}+1.0 & \cellcolor{worse4}+1.0 & \cellcolor{worse4}$-$1.1 & \cellcolor{better1}+0.3 & \cellcolor{worse2}$-$1.9 & \cellcolor{worse2}$-$2.4 & \cellcolor{better2}+1.3 & \cellcolor{better4}+0.6 \\
\midrule
\multirow{3}{*}{B} & \multirow{3}{*}{86M} & None & 40.0 & 48.7 & 76.1 & 52.7 & 49.2 & 81.2 & 58.9 & 73.7 & 2.09 & 0.66 \\
 & & $\Delta$ BFD & \cellcolor{better2}+1.4 & \cellcolor{better4}+5.1 & \cellcolor{worse1}+0.4 & \cellcolor{better1}$-$0.2 & \cellcolor{worse3}$-$0.7 & \cellcolor{worse2}$-$0.7 & \cellcolor{better1}+1.0 & \cellcolor{better1}+0.5 & \cellcolor{better4}+3.47 & \cellcolor{better2}+0.23 \\
 & & $\Delta$ INSID3 & \cellcolor{better4}+3.1 & \cellcolor{better4}+5.7 & \cellcolor{worse4}+2.2 & \cellcolor{worse4}+0.9 & \cellcolor{worse4}$-$1.0 & \cellcolor{better4}+1.4 & \cellcolor{worse1}$-$0.7 & \cellcolor{worse2}$-$2.5 & \cellcolor{better1}+0.67 & \cellcolor{better3}+0.42 \\
\midrule
\multirow{3}{*}{L} & \multirow{3}{*}{303M} & None & 48.5 & 54.7 & 64.0 & 42.4 & 63.1 & 87.2 & 53.0 & 72.7 & 2.14 & 0.64 \\
 & & $\Delta$ BFD & \cellcolor{worse1}$-$0.2 & \cellcolor{better1}+1.4 & \cellcolor{better1}$-$0.1 & \cellcolor{better2}$-$0.4 & \cellcolor{better1}+0.2 & \cellcolor{worse2}$-$0.5 & \cellcolor{worse1}$-$0.7 & 0.0 & \cellcolor{better4}+3.08 & \cellcolor{better2}+0.17 \\
 & & $\Delta$ INSID3 & \cellcolor{better4}+2.4 & \cellcolor{better2}+1.9 & \cellcolor{worse2}+0.7 & \cellcolor{better1}$-$0.1 & \cellcolor{better1}+0.1 & \cellcolor{worse2}$-$0.8 & \cellcolor{worse4}$-$4.1 & \cellcolor{worse3}$-$3.5 & \cellcolor{better1}+0.61 & \cellcolor{better2}+0.23 \\
\bottomrule
\end{tabular}}
\caption{DINOv3 across model sizes (Params: backbone parameters). Per size, the score without debiasing, then each method's change ($\Delta$): BFD fitted on COCO and INSID3 at $k=10\%$. Cell color is the change against no debiasing, blue indicates better direction and red worse.}
\label{tab:size_dinov3}
\end{table*}

\subsection{Semantic Results}
\paragraph{Semantic benchmarks across backbones.}
We expand on the semantic results of the main paper with the per-benchmark scores of every base backbone in Table~\ref{tab:scores-per-benchmark-with-the-random}. Without debiasing, DINOv3-B, DINOv2-B and C-RADIOv4 are the strongest backbones, SigLIP2-B trails them on most benchmarks, and MAE-B is close to chance. Debiasing helps most on these three strongest backbones, where INSID3 and BFD improve most benchmarks. The main exception is BFD on DINOv3-B at the object level of the hierarchical benchmarks (Pascal-O and SPIN-O), while it still improves their part level (Pascal-P and SPIN-P); this suggests that the component BFD removes also carries information about whole objects. On SigLIP2-B, post-hoc debiasing mostly lowers an already weaker segmentation, while MAE-B stays close to chance with or without it. RASA changes scores the least and ALiBi the most, in either direction.

\begin{table*}[t]
\centering
\resizebox{\linewidth}{!}{%
\begin{tabular}{llcccccccccc}
\toprule
 & & \multicolumn{9}{c}{Segmentation mIoU $\uparrow$} & \multicolumn{1}{c}{Keypoints $\uparrow$} \\
\cmidrule(lr){3-11} \cmidrule(lr){12-12}
Model & Method & COCO-20$^i$ & LVIS-92$^i$ & Pascal-O & SPIN-O & Pascal-P & SPIN-P & iSAID-5$^i$ & ISIC & SUIM & SPair-71k \\
\midrule
\multicolumn{2}{l}{Random guess} & 10.0 & 4.8 & 18.8 & 20.0 & 3.2 & 6.2 & 15.5 & 18.2 & 17.6 & 2.0 \\
\midrule
\multirow{5}{*}{DINOv3-B} & None & 46.7 & 24.8 & 62.9 & 82.9 & 17.8 & 35.2 & 31.9 & 40.3 & 43.1 & 48.7 \\
 & $\Delta$ BFD & \cellcolor{better2}+2.1 & \cellcolor{better4}+5.0 & \cellcolor{worse4}$-$7.2 & \cellcolor{worse2}$-$2.8 & \cellcolor{better3}+1.3 & \cellcolor{better2}+0.8 & \cellcolor{better3}+3.9 & \cellcolor{better1}+0.4 & \cellcolor{better4}+5.9 & \cellcolor{better4}+5.1 \\
 & $\Delta$ INSID3 & \cellcolor{better4}+4.2 & \cellcolor{better2}+2.9 & \cellcolor{better4}+7.7 & \cellcolor{better2}+2.0 & \cellcolor{better4}+2.1 & \cellcolor{better4}+2.3 & \cellcolor{better3}+3.8 & \cellcolor{better1}+0.3 & \cellcolor{better4}+5.5 & \cellcolor{better4}+5.7 \\
 & $\Delta$ RASA & \cellcolor{better1}+0.8 & \cellcolor{better1}+0.8 & \cellcolor{better2}+2.3 & \cellcolor{better1}+0.6 & \cellcolor{better2}+0.7 & \cellcolor{better2}+0.9 & \cellcolor{better1}+0.7 & \cellcolor{better1}+0.2 & \cellcolor{better1}+0.9 & \cellcolor{better1}+1.0 \\
 & $\Delta$ ALiBi & \cellcolor{worse4}$-$9.8 & \cellcolor{worse4}$-$5.0 & \cellcolor{better2}+3.3 & \cellcolor{worse4}$-$9.1 & \cellcolor{worse4}$-$3.9 & \cellcolor{worse4}$-$12.6 & \cellcolor{worse4}$-$12.5 & \cellcolor{worse4}$-$17.8 & \cellcolor{worse4}$-$12.8 & \cellcolor{worse2}$-$1.8 \\
\midrule
\multirow{5}{*}{DINOv2-B reg} & None & 38.2 & 28.9 & 31.5 & 55.3 & 25.3 & 33.5 & 32.6 & 48.9 & 38.9 & 52.1 \\
 & $\Delta$ BFD & \cellcolor{better1}+1.3 & \cellcolor{better2}+1.9 & \cellcolor{better1}+0.5 & \cellcolor{better1}+1.0 & \cellcolor{better1}+0.5 & \cellcolor{better2}+0.8 & \cellcolor{better2}+2.7 & \cellcolor{better1}+0.6 & \cellcolor{better2}+2.4 & \cellcolor{better1}+0.9 \\
 & $\Delta$ INSID3 & \cellcolor{better2}+2.4 & \cellcolor{better2}+1.8 & \cellcolor{better1}+2.0 & \cellcolor{better1}+1.1 & \cellcolor{better2}+0.8 & \cellcolor{better2}+0.6 & \cellcolor{better2}+2.4 & \cellcolor{better1}+0.3 & \cellcolor{better2}+2.5 & \cellcolor{worse1}$-$0.1 \\
 & $\Delta$ RASA & \cellcolor{better1}+0.8 & \cellcolor{better1}+0.9 & \cellcolor{better1}+0.8 & \cellcolor{better1}+0.4 & 0.0 & \cellcolor{better1}+0.4 & \cellcolor{better1}+1.2 & \cellcolor{better1}+0.1 & \cellcolor{better1}+1.1 & \cellcolor{better1}+0.9 \\
 & $\Delta$ ALiBi & \cellcolor{better4}+7.0 & \cellcolor{better1}+1.5 & \cellcolor{better4}+9.4 & \cellcolor{better4}+7.6 & \cellcolor{better2}+0.9 & \cellcolor{worse4}$-$3.4 & \cellcolor{worse1}$-$0.5 & \cellcolor{worse4}$-$15.3 & \cellcolor{better3}+3.4 & \cellcolor{worse2}$-$1.9 \\
\midrule
\multirow{4}{*}{SigLIP2-B} & None & 29.5 & 19.4 & 39.9 & 50.8 & 12.7 & 17.0 & 26.0 & 32.8 & 31.2 & 29.7 \\
 & $\Delta$ BFD & \cellcolor{worse3}$-$3.2 & \cellcolor{better1}+0.2 & \cellcolor{worse4}$-$8.3 & \cellcolor{worse4}$-$6.0 & \cellcolor{worse2}$-$0.7 & \cellcolor{worse4}$-$1.9 & \cellcolor{worse4}$-$5.7 & \cellcolor{worse4}$-$3.1 & \cellcolor{worse1}$-$1.3 & \cellcolor{better1}+1.4 \\
 & $\Delta$ INSID3 & \cellcolor{worse1}$-$0.9 & \cellcolor{better1}+0.5 & \cellcolor{worse2}$-$3.5 & \cellcolor{worse2}$-$2.9 & \cellcolor{worse1}$-$0.5 & \cellcolor{worse3}$-$1.4 & \cellcolor{worse4}$-$4.4 & \cellcolor{worse3}$-$1.6 & \cellcolor{worse1}$-$0.8 & \cellcolor{better1}+0.8 \\
 & $\Delta$ RASA & \cellcolor{better1}+0.1 & \cellcolor{better1}+0.1 & \cellcolor{worse1}$-$0.2 & 0.0 & \cellcolor{worse1}$-$0.3 & \cellcolor{better1}+0.1 & \cellcolor{better1}+0.1 & \cellcolor{worse1}$-$0.1 & \cellcolor{better1}+0.1 & \cellcolor{worse1}$-$0.3 \\
\midrule
\multirow{4}{*}{C-RADIOv4-SO400M} & None & 48.6 & 30.0 & 65.3 & 78.1 & 18.6 & 29.2 & 25.6 & 22.7 & 34.4 & 57.6 \\
 & $\Delta$ BFD & \cellcolor{better4}+5.2 & \cellcolor{better4}+6.6 & \cellcolor{worse2}$-$2.7 & \cellcolor{worse1}$-$0.6 & \cellcolor{better3}+1.2 & 0.0 & \cellcolor{better2}+2.0 & 0.0 & \cellcolor{better2}+2.4 & \cellcolor{better1}+1.3 \\
 & $\Delta$ INSID3 & \cellcolor{better4}+4.4 & \cellcolor{better3}+3.4 & \cellcolor{better2}+2.4 & \cellcolor{better1}+0.9 & \cellcolor{better3}+1.5 & \cellcolor{better2}+1.0 & \cellcolor{better1}+1.4 & 0.0 & \cellcolor{better1}+0.3 & \cellcolor{better1}+1.0 \\
 & $\Delta$ RASA & \cellcolor{better1}+0.2 & 0.0 & \cellcolor{better1}+0.6 & \cellcolor{better1}+0.7 & \cellcolor{better2}+0.6 & \cellcolor{better1}+0.1 & 0.0 & 0.0 & 0.0 & 0.0 \\
\midrule
\multirow{4}{*}{MAE-B} & None & 10.5 & 5.5 & 18.5 & 22.3 & 3.3 & 6.3 & 20.6 & 20.4 & 19.7 & 6.0 \\
 & $\Delta$ BFD & \cellcolor{worse1}$-$0.4 & \cellcolor{worse1}$-$0.1 & \cellcolor{worse1}$-$0.8 & \cellcolor{worse1}$-$0.9 & \cellcolor{better1}+0.3 & \cellcolor{worse1}$-$0.1 & 0.0 & \cellcolor{worse2}$-$1.2 & \cellcolor{worse2}$-$1.7 & \cellcolor{worse1}$-$0.2 \\
 & $\Delta$ INSID3 & \cellcolor{worse1}$-$0.1 & 0.0 & \cellcolor{better1}+0.2 & \cellcolor{better1}+0.1 & \cellcolor{worse1}$-$0.1 & \cellcolor{better1}+0.1 & \cellcolor{worse1}$-$0.4 & \cellcolor{better1}+0.1 & \cellcolor{worse1}$-$0.2 & \cellcolor{worse1}$-$0.3 \\
 & $\Delta$ RASA & 0.0 & \cellcolor{worse1}$-$0.1 & 0.0 & 0.0 & 0.0 & \cellcolor{worse1}$-$0.1 & \cellcolor{better1}+0.1 & \cellcolor{better1}+0.1 & 0.0 & 0.0 \\
\bottomrule
\end{tabular}}
\caption{Scores on the semantic benchmarks at the default settings: BFD fitted on COCO, INSID3 at $k=10\%$, RASA with all its planes, fitted on VOC, and ALiBi (ours) where its checkpoint has run. Pascal-O and Pascal-P: the object and the part level of the hierarchical Pascal-Part; SPIN-O and SPIN-P: those of SPIN. Random guess: a mask with each pixel foreground with probability 1/2, and a uniformly random point for SPair-71k. Per model, the first row is the score without debiasing and the next ones each method's change against it ($\Delta$). Cell color is the change against no debiasing, blue indicates better direction and red worse.}
\label{tab:scores-per-benchmark-with-the-random}
\end{table*}

\newcommand{\tauheader}{%
 & \multicolumn{2}{c}{$\tau{=}0.2$} & \multicolumn{2}{c}{$\tau{=}0.3$} & \multicolumn{2}{c}{$\tau{=}0.4$} & \multicolumn{2}{c}{$\tau{=}0.6$} & \multicolumn{2}{c}{$\tau{=}0.75$} & \multicolumn{2}{c}{$\tau{=}0.8$} \\
\cmidrule(lr){2-3}\cmidrule(lr){4-5}\cmidrule(lr){6-7}\cmidrule(lr){8-9}\cmidrule(lr){10-11}\cmidrule(lr){12-13}
Backbone & None & $d{=}500$ & None & $d{=}500$ & None & $d{=}500$ & None & $d{=}500$ & None & $d{=}500$ & None & $d{=}500$ \\}

\clearpage
\subsection{Visualizing Positional Bias and Debiasing}
\begin{figure*}[h]
  \centering
  \includegraphics[width=\textwidth]{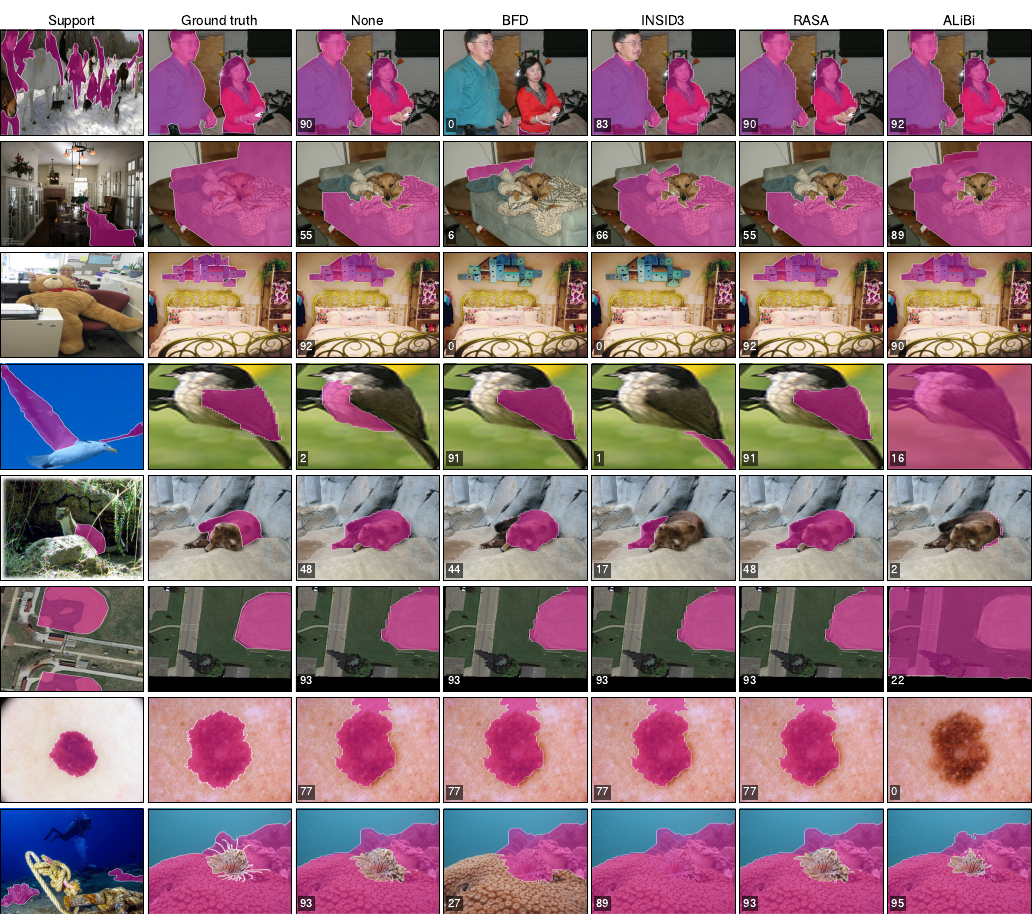}
  \caption{Qualitative in-context segmentation with DINOv3-B, without debiasing (None) and after BFD, INSID3 (k=10\%), RASA(d=18) and ALiBi. Each row is one episode, from a different benchmark. The first column is the support image with its mask, and the second is the query image with its ground-truth mask; the remaining columns are the query masks each method predicts from that support. Masks are drawn in magenta with a white outline. The number in each prediction is its IoU (\%). For each benchmark, the row shown is the one out of 12 candidate episodes where the methods' IoUs differ the most.}
  \label{fig:qual_segmentation}
\end{figure*}

\begin{figure*}[h]
  \centering
  \includegraphics[width=\textwidth]{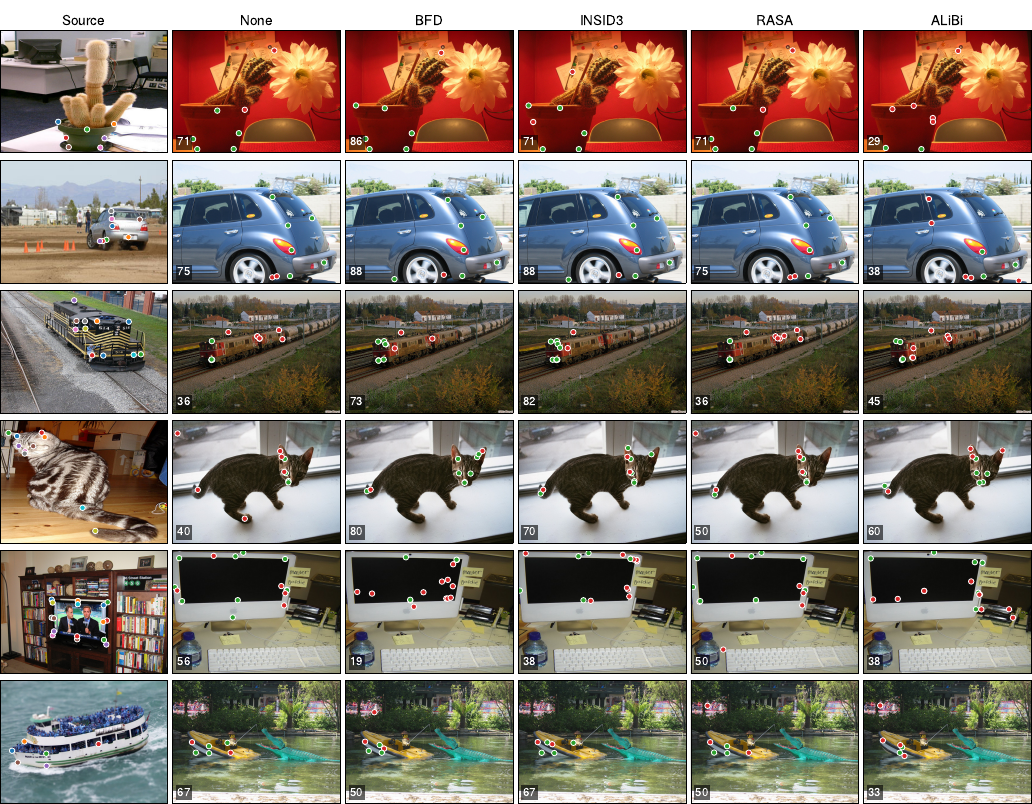}
  \caption{Qualitative keypoint matching on SPair-71k with DINOv3-B, without debiasing (None) and after BFD, INSID3 (k=10\%), RASA(d=18) and ALiBi. Each row is one image pair, from a different category. The first column is the source image with its annotated keypoints; the remaining columns are the keypoints each method predicts in the target image, in green when within the PCK@0.10 threshold (10\% of the larger side of the target object's bounding box) and in red otherwise. The number in each prediction is the pair's PCK@0.10 (\%). For each category, the row shown is the one out of 60 randomly drawn pairs with at least 5 keypoints where the methods' PCKs differ the most.}
    
  \label{fig:qual_keypoints}
\end{figure*}

\begin{figure*}[h]
  \centering
  \begin{subfigure}{\textwidth}
    \centering
    \includegraphics[width=\textwidth,height=0.43\textheight,keepaspectratio]{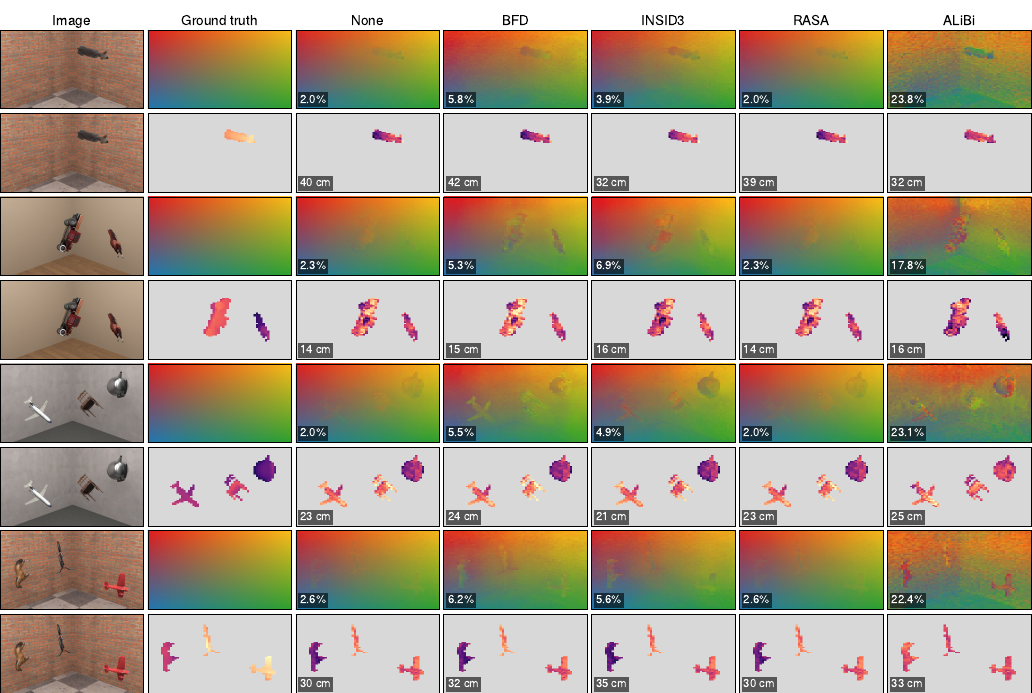}
    \caption{Linear probe (ridge regression).}
    \label{fig:qual_geometry_linear}
  \end{subfigure}

  \vspace{0.6em}

  \begin{subfigure}{\textwidth}
    \centering
    \includegraphics[width=\textwidth,height=0.43\textheight,keepaspectratio]{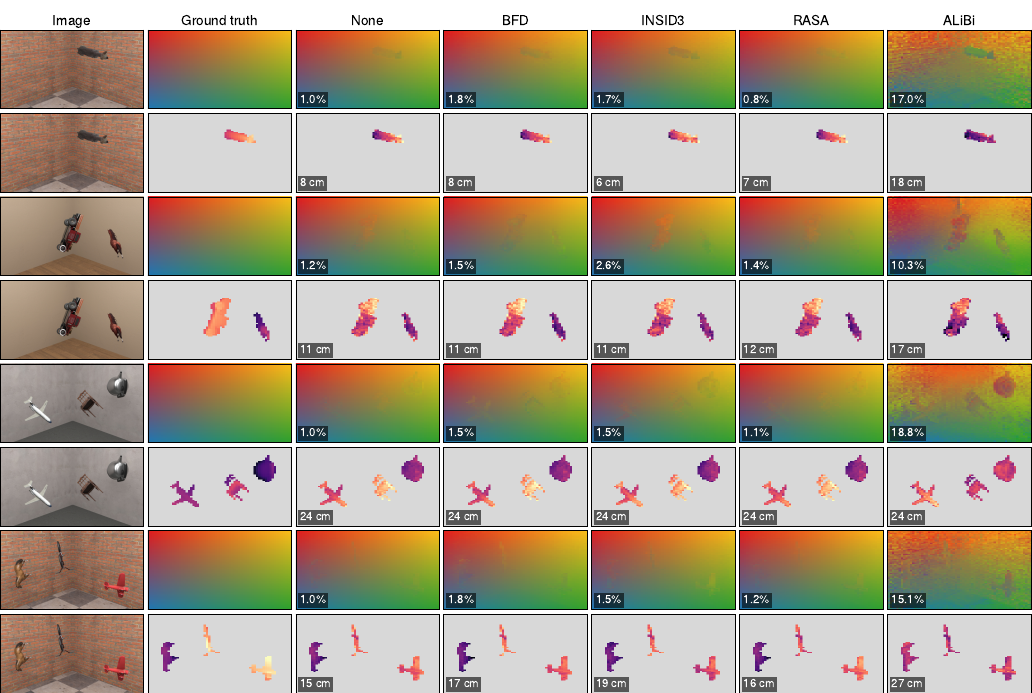}
    \caption{MLP probe (two layers, 512 hidden units).}
    \label{fig:qual_geometry_mlp}
  \end{subfigure}
  \caption{Qualitative geometric probing on PROPOSE test scenes with DINOv3-B, without debiasing (None) and after BFD, INSID3 (k=10\%), RASA(d=18) and ALiBi. \emph{Position} row: a probe predicts the 2D location of every patch on the $64{\times}64$ grid, which are coloured by its predicted location with a 2D colour map, so the ground truth is a smooth gradient. The metric shown is the mean distance between predicted and true patch centres, in \% of image width. \emph{Depth} row: a probe predicts metric depth for the object patches; Near is bright, far is dark. The number is the mean absolute error in cm. Probes for both tasks are fitted on the same 300 PROPOSE training images for every method: (a) linear and (b) MLP.}
  \label{fig:qual_geometry}
\end{figure*}

\paragraph{Qualitative results.}
We complement the quantitative results with qualitative comparisons of the debiasing methods (INSID3, BFD, RASA and ALiBi). Fig.~\ref{fig:qual_segmentation} shows one-shot in-context segmentation predictions, Fig.~\ref{fig:qual_keypoints} semantic correspondences on SPair-71k, and Fig.~\ref{fig:qual_geometry_linear}-~\ref{fig:qual_geometry_mlp} probe predictions for the geometric tasks on PROPOSE, each without and with debiasing.

\begin{figure*}[h]
  \centering
  \includegraphics[width=0.8\textwidth]{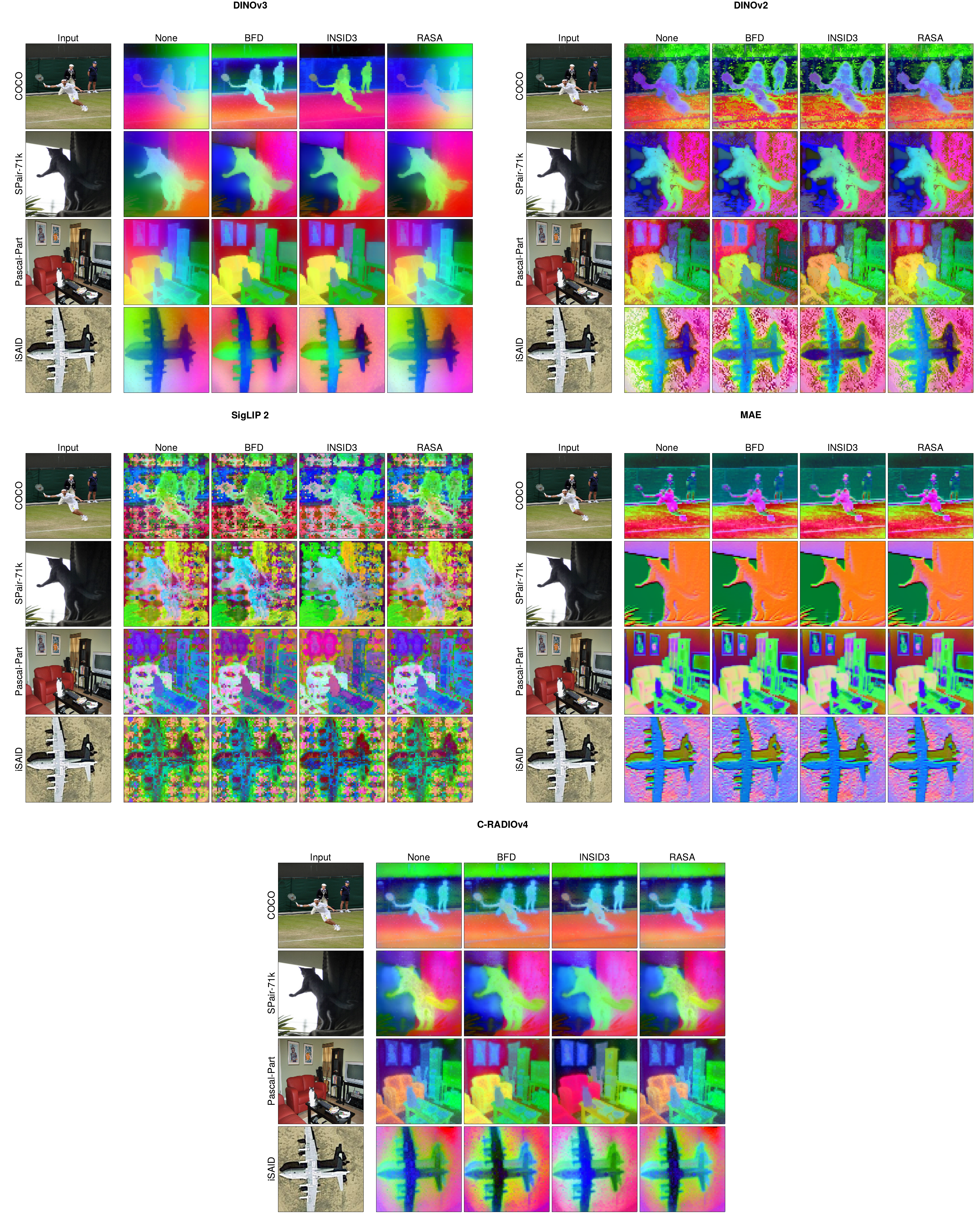}
  \caption{\textbf{PCA of patch features before and after debiasing.} One block per base backbone (DINOv3-B, DINOv2-B reg, SigLIP2-B, MAE-B and C-RADIOv4-SO400M). In each block, the rows are one image each from COCO, SPair-71k, Pascal-Part and iSAID, and the columns are the input and the last-layer patch features with no debiasing (None) and after BFD, INSID3 ($k=50\%$) and RASA. Each panel is a per-image PCA, with the top three components shown as RGB; the component order and signs are matched across panels so that colors are comparable.}
  \label{fig:pca_grid_base}
\end{figure*}

\paragraph{Feature PCA before and after debiasing.}
Fig.~\ref{fig:pca_grid_base} visualises what debiasing changes in the output features. For each of the five vision foundation models, we show the top three principal components of the last-layer patch features of single images as RGB, without debiasing and after each of the four methods. Positional bias appears as smooth colour gradients across the image that follow the patch grid rather than the image content; a method that removes it leaves colours that follow objects and parts instead.

\paragraph{Positional field across depth.}
Figs.~\ref{fig:supp_pca_dinov2}--\ref{fig:supp_pca_radio} show how absolute position is organised inside each model. For every readout layer (rows), we plot the first three principal components of the positional factor $\mu_p$, estimated on 5{,}000 COCO images, seen from six camera angles (columns). Each point is one patch position, coloured by its location on the image grid (shown in the caption); row labels give the share of the factor's variance explained by PC1-3. A model encodes 2D position when the points recover the grid structure, and the rows show at which depth this structure appears and whether it persists to the output.


\clearpage

\newsavebox{\pcabox}
\newlength{\pcakeyw}
\newcommand{\pcaviews}[3]{%
  \begin{figure*}[p]
    \centering
    \sbox{\pcabox}{\includegraphics[height=0.86\textheight,width=\textwidth,keepaspectratio]{images/positional_pca_views_#1_all_readouts_nokey.pdf}}%
    \setlength{\pcakeyw}{0.093\wd\pcabox}
    \usebox{\pcabox}\\[16pt]
    \begin{minipage}[c]{\pcakeyw}
      \includegraphics[width=\pcakeyw]{images/positional_pca_views_#1_all_readouts_nokey_key.pdf}%
      \llap{\raisebox{\dimexpr\pcakeyw+2pt\relax}[0pt][0pt]{\makebox[\pcakeyw]{\scriptsize\shortstack{Position\\color}}}}%
    \end{minipage}\hspace{1em}%
    \begin{minipage}[c]{\dimexpr\textwidth-\pcakeyw-1em\relax}
      \setlength{\abovecaptionskip}{0pt}\setlength{\belowcaptionskip}{0pt}%
      \caption{#2: PC1--3 of $\mu_p$ at every readout (rows), seen from six camera angles (columns). Each point is one patch position, colored by its place on the image grid (left). #3}
      \label{fig:supp_pca_#1}
    \end{minipage}
  \end{figure*}}

\pcaviews{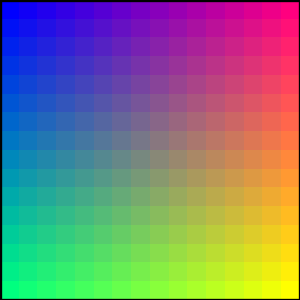}{DINOv2-B/14 with registers (224\,px, $16{\times}16$ grid)}{}
\pcaviews{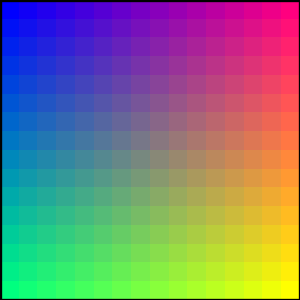}{DINOv3-B/16 (256\,px, $16{\times}16$ grid)}{}
\pcaviews{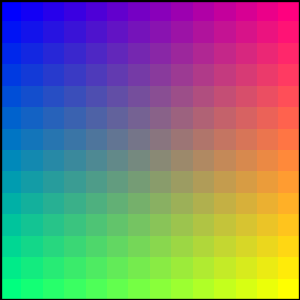}{MAE-B/16 (224\,px, $14{\times}14$ grid)}{}
\pcaviews{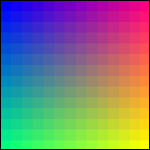}{SigLIP\,2-B/16 (224\,px, $14{\times}14$ grid)}{}
\pcaviews{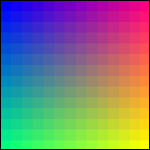}{C-RADIOv4-H (224\,px, $14{\times}14$ grid)}{Its 32 blocks are read out at 12 matched relative depths; row labels give the block index, and readout~0 is the patch embedding.}

\clearpage


\end{document}